\pdfoutput=1
\documentclass[11pt]{article}

\usepackage[preprint]{acl}

\usepackage{times}
\usepackage{latexsym}
\usepackage{amssymb} %
\usepackage[T1]{fontenc}
\usepackage[utf8]{inputenc}
\usepackage{microtype}
\usepackage{inconsolata}
\usepackage{graphicx}
\usepackage{fontawesome5} %
\DeclareRobustCommand{\ghicon}{\raisebox{-0.12em}{\faGithub}}
\DeclareRobustCommand{\hficon}{\raisebox{-0.2em}{\includegraphics[height=1.05em]{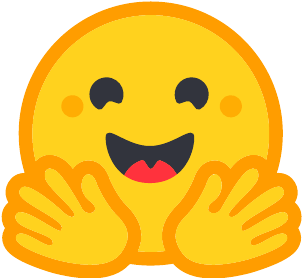}}} %
\usepackage{booktabs}
\usepackage{pifont}

\usepackage{colortbl}
\usepackage{tabularx}
\usepackage{enumitem}
\usepackage[most]{tcolorbox}
\newtcolorbox{promptbox}[1]{width=\textwidth, colback=gray!15, colframe=gray!70, coltitle=white, colbacktitle=gray,
  title=\texttt{#1}, fonttitle=\bfseries\sffamily, fontupper=\scriptsize, boxrule=0.4mm, arc=2mm,
  left=2mm, right=2mm, top=1mm, bottom=1mm, sharp corners=south, enhanced jigsaw}
\newtcolorbox{examplebox}[1]{width=\linewidth, colback=gray!15, colframe=gray!70, coltitle=white, colbacktitle=gray,
  title=\texttt{#1}, fonttitle=\bfseries\sffamily, fontupper=\scriptsize, boxrule=0.4mm, arc=2mm,
  left=2mm, right=2mm, top=1mm, bottom=1mm, sharp corners=south, enhanced jigsaw, equal height group=between} %
\definecolor{tpneg}{HTML}{4F63C9}\definecolor{tppos}{HTML}{E2507F} %
\newcommand{\tpN}[1]{\textcolor{tpneg!80!black}{#1}}
\newcommand{\tpP}[1]{\textcolor{tppos!80!black}{#1}}
\newcommand{\tpscaleL}{\tikz[baseline=-0.55ex]{\foreach \i/\c in {0/tpneg,1/tpneg!60!gray!50,2/tpneg!30!gray!40}{\fill[\c] (\i*0.138,0) circle (0.05);}}\rlap{\hspace{1.1pt}\tikz[baseline=-0.55ex]{\fill[gray!45] (0,0) circle (0.05);}}} %
\newcommand{\tpscaleR}{\tikz[baseline=-0.55ex]{\foreach \i/\c in {0/tppos!30!gray!40,1/tppos!60!gray!50,2/tppos}{\fill[\c] (\i*0.138,0) circle (0.05);}}} %
\newcommand{\pvar}[1]{\textcolor{red!70!black}{\textbf{\{#1\}}}} %
\newcommand{\phead}[1]{{\normalsize\textbf{\# #1}}\par}          %

\definecolor{markgreen}{RGB}{30,140,70}
\definecolor{markred}{RGB}{205,50,50}
\definecolor{markorange}{RGB}{225,140,20}
\definecolor{oursrow}{RGB}{232,241,252}
\newcommand{\cmark}{{\color{markgreen}\ding{51}}}          %
\newcommand{\xmark}{{\color{markred}\ding{55}}}            %
\newcommand{\tmark}{{\color{markorange}\scalebox{0.75}{\ding{115}}}} %
\definecolor{mkpink}{HTML}{E2507F}
\newcommand{\mk}[1]{{\color{mkpink}\ding{\numexpr201+#1\relax}}}

\newcommand{\ours}{\mbox{KokoroChat-M\textsuperscript{3}}} %

\definecolor{newtext}{RGB}{0,80,170}
\definecolor{upred}{RGB}{205,0,0} %
\newcommand{\ftup}{\mbox{\textcolor{upred}{\scalebox{1.35}{$\scriptstyle\blacktriangle$}}}}
\newcommand{\ftdown}{\mbox{\scalebox{1.35}{$\scriptstyle\blacktriangledown$}}}

\newcolumntype{Q}{>{\color{red}}r} %

\title{KokoroChat-M$^3$: A Multimodal, Multi-Session Japanese Role-Playing Counseling Dataset with Moment-Level Client Feedback}

\author{
  Zhiyang Qi\textsuperscript{1},
  Fujio Toriumi\textsuperscript{1},
  Michimasa Inaba\textsuperscript{2} \\
  \textsuperscript{1}The University of Tokyo \\
  \textsuperscript{2}The University of Electro-Communications \\
  \texttt{zhiyangqi@g.ecc.u-tokyo.ac.jp}, \texttt{m-inaba@uec.ac.jp} \\[6pt]
  \ghicon~\href{https://github.com/ZhiyangQi/KokoroChat-M3}{\texttt{https://github.com/ZhiyangQi/KokoroChat-M3}} \\
  \hficon~\href{https://huggingface.co/datasets/ZhiyangQi/KokoroChat-M3-Video}{\texttt{https://huggingface.co/datasets/ZhiyangQi/KokoroChat-M3-Video}}}

\begin{document}
\maketitle
\suppressfloats[t] %

\begin{abstract}
Psychological counseling is a complex, evolving interactive process: clients convey their states through words, facial expressions, voice, and pauses, and change emerges over multiple sessions.
However, counseling datasets involving human participants remain scarce and predominantly text-only, and the few multimodal ones cover single sessions or cannot be redistributed due to privacy concerns.
We present \textbf{\ours{}}, a \textbf{m}ultimodal, \textbf{m}ulti-session Japanese counseling dataset with \textbf{m}oment-level client feedback.
To enable data sharing, recruited participants role-play clients following expert-revised scenarios, each holding three weekly sessions with the same professional counselor via online video calls.
Since clients' moment-to-moment experiences are difficult to perceive from the outside, we obtain valuable first-person records of them, following Interpersonal Process Recall: after each session, clients review the recording and rate their state and reaction to the counselor's preceding utterance at 10 fixed and 10 self-selected time points.
\ours{} comprises 135 sessions (106 hours) from 45 clients and 16 counselors, with 2,700 rated time points.
Experiments on predicting these ratings show that the task is challenging even for state-of-the-art multimodal LLMs, and demonstrate the value of \ours{}: both fine-tuning on it and drawing on the client's previous sessions improve the predictions.
\end{abstract}

\begin{figure}[t!]
  \centering
  \includegraphics[width=\columnwidth]{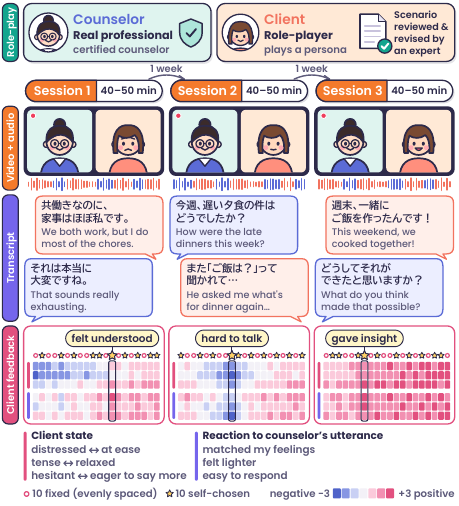}
  \caption{\textbf{Overview of \ours{}.}
    A professional counselor and a client role-player hold three online sessions.
    After each session, the client reviews the recording and gives moment-level feedback at 20 time points (10 fixed and 10 self-chosen): six ratings of their state and reaction to the counselor's latest utterance.}
  \label{fig:teaser}
\end{figure}

\begin{table*}[t]
  \centering
  \small
  \setlength{\tabcolsep}{4.05pt} %
  \renewcommand{\arraystretch}{1.1}
  \begin{tabular}{lccrcrrccccc}
    \toprule
    \textbf{Dataset} & \textbf{Lang.} & \textbf{Source} & \textbf{\#Dial.} & \textbf{\#Part.} & \textbf{Hours} & \textbf{Min.} & \textbf{T} & \textbf{A} & \textbf{V} & \textbf{MS} & \textbf{Public} \\
    \midrule
    \multicolumn{12}{l}{\textit{Collected from existing recordings}} \\
    MEDIC~\citep{zhu2023medic} & Zh & Teaching video & 38 & -- & 11.3 & 17.8 & \cmark & \cmark & \cmark & \xmark & \tmark \\
    MESC~\citep{chu2024towards} & En & TV drama & 1,019 & -- & 18.4\rlap{$^\ddagger$} & -- & \cmark & \cmark & \cmark & \xmark & \tmark \\
    EMMI~\citep{galland2024emmi} & En & YouTube & 285 & -- & 21.4 & 4.5 & \cmark & \cmark & \cmark & \xmark & \tmark \\
    \citet{haydarov-etal-2025-towards} & En & YouTube & 1,441 & -- & 163.6 & 6.8 & \cmark & \cmark & \cmark & \xmark & \tmark \\
    CBT-Audio~\citep{hu2026cbtaudio} & En & YouTube & 96 & -- & 20.0 & 12.5 & \cmark & \cmark & \xmark & \xmark & \tmark \\
    MOCC~\citep{zheng2026mocc} & En & YouTube+AS & 3,709 & -- & 202.6 & 3.3 & \cmark & \cmark & \cmark & \xmark & \xmark \\
    \midrule
    \multicolumn{12}{l}{\textit{Newly recorded}} \\
    CUEMPATHY~\citep{tao2022cuempathy} & Yue & Real & 156 & 39\,/\,39 & 130.0 & 50.0 & \cmark & \cmark & \xmark & \cmark & \xmark \\
    \citet{nakano2022detecting} & Ja & Real & 48 & 48\,/\,4 & 17.6 & 22.0 & \cmark & \cmark & \cmark & \xmark & \xmark \\
    ConvCounsel~\citep{chen2024convcounsel} & Zh & Role-play & 40 & -- & 16.4 & 24.6 & \cmark & \cmark & \xmark & \xmark & \xmark \\
    TU-OCDC~\citep{takanabe-etal-2024-multimodal} & Ja & Real & 50 & 50\,/\,1 & 25.0 & 30.0 & \cmark & \cmark & \cmark & \xmark & \cmark$^\dagger$ \\
    \midrule
    \rowcolor{oursrow}
    \textbf{\ours{} (Ours)} & Ja & Role-play & 135 & 45\,/\,16 & 106.1 & 47.2 & \cmark & \cmark & \cmark & \cmark & \cmark \\
    \bottomrule
  \end{tabular}
  \caption{\textbf{Comparison of multimodal counseling dialogue datasets.}
    Yue: Cantonese; AS: Alexander Street video library; \#Part.: clients\,/\,counselors; Min.: average minutes per dialogue; T/A/V: text/audio/video; MS: multi-session (the same client appears in multiple sessions).
    Public: \cmark{} raw audio/video available (including upon application); \tmark{} only URLs, timestamps, or features; \xmark{} not released.
    $^\dagger$Client video only. $^\ddagger$As reported by \citet{zheng2026mocc}.}
  \label{tab:related}
\end{table*}

\section{Introduction}
\label{sec:intro}

Mental health problems are a growing social concern, while professional counseling resources remain insufficient~\citep{who2022worldmentalhealth}.
Large language models (LLMs) have shown promise for supporting mental health care~\citep{hua2025large,casu2024ai}, but psychological counseling is a complex interactive process that evolves on two time scales.
Within a session, clients convey their states not only through words but also through facial expressions, voice, and pauses, and counselors attend to these cues when responding~\citep{ivey2018intentional,hill2019helping}.
Across sessions, change emerges gradually as the client and counselor build on what they discussed before~\citep{wang-etal-2026-psychological}.
Understanding and supporting counseling therefore requires data that capture both nonverbal behavior and the course of multiple sessions.

However, existing data fall short of this need.
Many recent counseling datasets are synthesized with LLMs~\citep{qiu-etal-2024-smile,zhang-etal-2024-cpsycoun,lee-etal-2024-cactus,xie-etal-2025-psydt}, which makes them easy to scale, but such data contain only text and cannot reflect how real people speak and behave.
In contrast, counseling datasets involving human participants remain scarce and predominantly text-only~\citep{liu-etal-2021-towards,wu2022annomi,li-etal-2023-understanding,qi-etal-2025-kokorochat}, and recent multi-session resources are also limited to text~\citep{wang-etal-2026-psychological,pan-etal-2026-psycheval}.
As summarized in Table~\ref{tab:related}, multimodal counseling datasets are either collected from existing recordings, such as therapy videos on public platforms, whose recordings are usually not redistributed and whose participants and recording conditions cannot be controlled, or newly recorded for research, which are small and rarely shared because of privacy concerns.
Moreover, nearly all of them contain only one session per client and thus cannot be used to study how clients and the counseling process change across sessions.

We present \textbf{\ours{}}, a \textbf{m}ultimodal, \textbf{m}ulti-session Japanese counseling dataset with \textbf{m}oment-level client feedback.
To enable data sharing, we adopt a role-play design.
As shown in Figure~\ref{fig:teaser}, recruited participants play clients following scenarios that are built from KokoroChat~\citep{qi-etal-2025-kokorochat} and revised by experts, while professional counselors conduct the sessions as in their practice.
The scenarios contain no scripted lines; clients follow the specified settings and describe their concerns in their own words.
Each client attends three online video sessions of 40--50 minutes with the same counselor at one-week intervals.

Beyond the dialogues, \ours{} records how each session was experienced.
After each session, both the client and the counselor complete a post-session questionnaire.
However, session-level questionnaires~\citep{horvath1989wai,liu-etal-2021-towards,qi-etal-2025-kokorochat} alone do not reveal when a session went well or poorly, and labels assigned by third-party annotators reflect what an observer infers, whereas clients' moment-to-moment experiences are often difficult to perceive from the outside.
Therefore, in addition to the standard post-session questionnaires, we also collect moment-level feedback.
Specifically, following Interpersonal Process Recall~\citep{elliott1986ipr}, right after each session, the client rewatches the recording and gives feedback at 20 time points: 10 fixed points spread over the session and 10 points selected by the client.
At each point, the client rates their own state (e.g., distressed vs.\ at ease) and their reaction to the counselor's preceding utterance (e.g., whether it matched their feelings) on six 7-point scales.

In total, we collected 135 sessions (106 hours) from 45 clients and 16 counselors.
Using the moment-level feedback as ground truth, we introduce moment-level client feedback prediction, a task in which a model infers how the client experienced the counselor's utterance at a given time point.
Experiments show that the task is challenging even for state-of-the-art multimodal LLMs.

Our contributions are threefold.
(1) We collect \ours{}, to our knowledge the first publicly available counseling dataset with video, audio, and text and multiple sessions per client: 135 Japanese role-play sessions in which each client meets the same professional counselor three times.
(2) We provide detailed moment-level client feedback: first-person ratings of the client's state and reaction at 20 time points per session, aligned with the recordings and comparable across sessions, together with post-session questionnaires from both sides.
(3) Through experiments on moment-level client feedback prediction, we show that inferring clients' experiences is challenging even for state-of-the-art multimodal LLMs, that nonverbal cues help some open-weight models, that fine-tuning on \ours{} improves an open-weight model, and that the client's previous sessions help predict their experiences in later sessions.

\section{Related Work}
\label{sec:related}

\subsection{Counseling AI and Dialogue Datasets}
\label{sec:related-datasets}

Several studies have explored the potential of LLMs for psychological counseling by fine-tuning them on counseling dialogues~\citep{chen-etal-2023-soulchat,liu2023chatcounselor,qiu-etal-2024-smile,lee-etal-2024-cactus}.
The underlying datasets are mostly text-only.
Some are built from human interactions, such as emotional support chats between crowdworkers~\citep{liu-etal-2021-towards}, transcripts of motivational interviewing demonstration videos~\citep{wu2022annomi}, privacy-preserving reconstructions of real online counseling~\citep{qiu-lan-2025-psydial}, and role-plays by trained counselors~\citep{qi-etal-2025-kokorochat}; others are synthesized with LLMs~\citep{qiu-etal-2024-smile,zhang-etal-2024-cpsycoun,lee-etal-2024-cactus,xie-etal-2025-psydt}.
Recent work has begun to treat counseling as a process that unfolds over multiple sessions~\citep{wang-etal-2026-psychological,pan-etal-2026-psycheval}, but these resources are also text-only.

Beyond text, some studies have begun to build multimodal counseling and emotional support systems~\citep{chu2024towards,zheng2026mocc}.
Table~\ref{tab:related} summarizes counseling datasets that include audio or video.
Datasets collected from existing recordings, such as a TV drama~\citep{chu2024towards}, teaching videos~\citep{zhu2023medic}, and therapy sessions on video platforms~\citep{galland2024emmi,haydarov-etal-2025-towards,hu2026cbtaudio,zheng2026mocc}, can reach a large scale.
However, the participants and recording conditions are fixed by the original producers, sessions are rarely linked across time, and the recordings themselves are usually not redistributed.
Datasets newly recorded for research~\citep{tao2022cuempathy,nakano2022detecting,chen2024convcounsel,takanabe-etal-2024-multimodal} control participants and recording conditions, but they are small and mostly unavailable to other researchers.
Large clinical corpora of real therapy recordings exist, such as over 5,000 sessions from a university counseling center~\citep{flemotomos2022automated}, but they must remain within the institutions that hold them.
Only CUEMPATHY~\citep{tao2022cuempathy} follows the same client across sessions, and it provides audio without video, with access restricted to the original research team.
We therefore prioritize openness and collect data through role-play, so that the video, audio, and transcripts can be shared with other researchers, and we follow each client over three sessions.

Outside counseling, EmpathicStories++~\citep{shen-etal-2024-empathicstories} records video, audio, and text over a month-long in-home deployment in which participants share personal stories with an AI agent.
In contrast, each session in \ours{} is a counseling conversation between two humans, and the same client--counselor pair meets three times about the same concern.

\begin{figure*}[t]
  \centering
  \includegraphics[width=\textwidth]{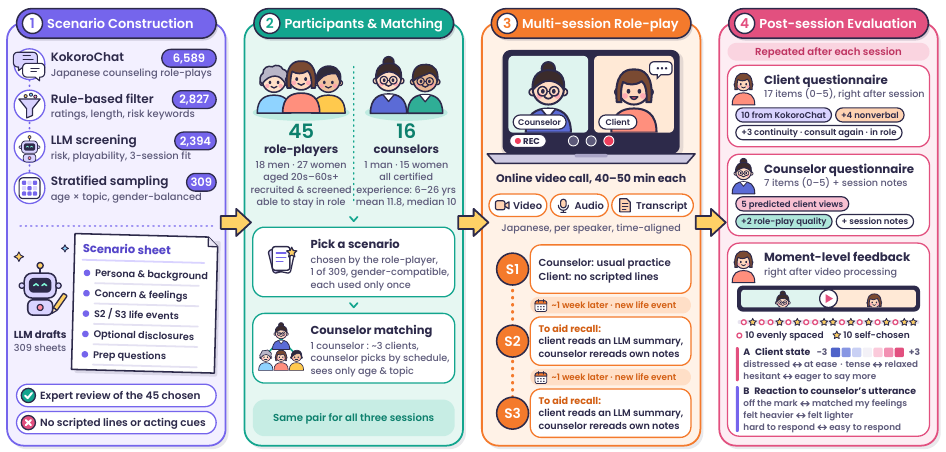}
  \caption{\textbf{Data collection pipeline of \ours{}.}
    (1) Persona scenarios are built from KokoroChat and reviewed by an expert.
    (2) Role-players choose a scenario and are matched with professional counselors.
    (3) Each pair holds three online sessions about one week apart.
    (4) After each session, both sides fill in a questionnaire, and the client role-player then gives moment-level feedback.}
  \label{fig:pipeline}
\end{figure*}

\subsection{Client Feedback in Counseling}
\label{sec:related-feedback}

How clients experience counseling is usually measured at the level of whole sessions.
In psychotherapy research, clients rate constructs such as the working alliance after a session~\citep{horvath1989wai}, and counseling datasets likewise collect session-level questionnaires from clients or help-seekers~\citep{liu-etal-2021-towards,li-etal-2023-understanding,qi-etal-2025-kokorochat}.
Finer-grained labels, such as client reactions~\citep{li-etal-2023-understanding} and empathy~\citep{zhu2023medic}, are typically assigned by third-party annotators and therefore reflect what an observer infers rather than what the client experienced.
ESConv~\citep{liu-etal-2021-towards} asks help-seekers to rate the helpfulness of the supporter after every two supporter utterances, but in text-only chat.

Self-reports anchored to specific moments have a long history in psychotherapy research: in Interpersonal Process Recall, clients review a recording of their own session and describe what they experienced at particular moments~\citep{elliott1986ipr}.
A similar retrospective procedure has been used to collect self-annotated emotions for multimodal recordings of debates~\citep{park2020kemocon}.
\ours{} brings this approach to counseling dialogue datasets.
After each session, clients rewatch the recording and rate both their own state and their reaction to the counselor's preceding utterance at 10 fixed and 10 self-selected time points.
The resulting moment-level, first-person labels are aligned with video, audio, and text, and can be tracked across sessions.

\section{Dataset Construction}
\label{sec:construction}

To collect high-quality data with fewer manual errors and delays and to make participation easier, we developed a web-based collection system (see Figure~\ref{fig:system} in Appendix~\ref{app:system} for screenshots).
The collection consists of the four steps in Figure~\ref{fig:pipeline}: scenario construction (\S\ref{sec:scenarios}), participant matching (\S\ref{sec:participants}), multi-session role-play (\S\ref{sec:recording}), and post-session evaluation (\S\ref{sec:feedback}); all steps except scenario construction are carried out on this system.

\subsection{Scenario Construction}
\label{sec:scenarios}

\paragraph{Source data.}
We build the client scenarios from KokoroChat~\citep{qi-etal-2025-kokorochat}, which contains 6,589 Japanese text-based counseling role-plays collected between March 2020 and September 2024, in which trained counselors played both roles and the clients described everyday concerns in detail.
After each session, the client rated 20 items on their impression of the session and the counselor's professional skills on a 0--5 scale (100 points in total).
We chose this dataset because, to our knowledge, it is the largest publicly available human-collected counseling dialogue dataset, so its topics are diverse and natural.

\paragraph{Filtering.}
As shown in Figure~\ref{fig:pipeline}~(1), we first filter the dialogues with rules.
Considering that dialogues with near-perfect scores may involve unusually smooth interactions that leave little room for change over multiple sessions, we exclude those scored 99 or 100.
To ensure enough information about the client for writing a scenario, we rank all dialogues by the total number of characters in the client's utterances and remove those below the median (852 characters).
To ensure the quality of the dataset, and considering how difficult such cases are to role-play, we remove dialogues whose client utterances contain high-risk keywords, such as those related to suicide, self-harm, abuse and violence, sexual victimization, and psychotic symptoms, leaving 2,827 dialogues.
We then use \texttt{gpt-6-luna} to screen each dialogue\footnote{\url{https://developers.openai.com/api/docs/models/gpt-6-luna}} for safety risks that keywords may miss, as well as whether a lay adult can play the client naturally, whether the concern can continue over three sessions, and whether the dialogue provides enough detail for a scenario.
From the 2,394 dialogues that pass the screening, we exclude concerns tied to a particular period, such as COVID-19 restrictions, and select up to ten for each combination of age group and topic while avoiding similar concerns; adding male personas to balance gender yields 309 candidates.

\paragraph{Construction.}
We use \texttt{gpt-6-luna} to construct the scenarios.
Each scenario describes the persona's profile, reason for seeking counseling, history, and current feelings.
For the second and third sessions, it also gives a life event in the preceding week, options for how the client feels after the previous session or what they are unsure about, from which the client later chooses according to how the actual sessions went, and facts and other details that the client may disclose if they feel ready.
The scenarios contain no scripted lines and no instructions on facial expressions or voice, so that nonverbal behavior arises naturally, and they prescribe no insights or outcomes, so that the course of the sessions depends on the interaction.
Any details that could identify individuals are replaced with fictional ones.

Each client-role player chooses one scenario by themselves, and each scenario is used by only one person.
Before the sessions, a Certified Public Psychologist (Japan's national license for psychologists) reviews and revises the 45 selected scenarios.
Details of the construction, the prompts, and an example scenario are given in Appendix~\ref{app:scenario}.

\subsection{Participant Recruitment and Matching}
\label{sec:participants}

\paragraph{Clients.}
We recruited client-role players through a recruitment company.
Applicants had to be at least 18, native speakers of Japanese, and able to stay in character as a given persona while conversing freely and naturally.
From about 300 applicants, we selected 65 with a balance of gender and age in mind, and 45 of them completed all three sessions (18 men and 27 women, from their 20s to their 60s or older).
Table~\ref{tab:client-demo} in Appendix~\ref{app:participants} gives the detailed distribution.

\paragraph{Counselors.}
The counselors were provided by a counseling service company.
Fifteen are women and one is a man, and all hold the Professional Psychological Counselor certification, issued by a Japanese industry association of counselors.
Most are in their 40s or older, with 11.8 years of counseling experience on average (median 10; range 6--26).

\paragraph{Matching.}
Each counselor chooses three clients in principle (one counselor took four and two took one) in the system based on the clients' availability (see Appendix~\ref{app:system}) and holds all three sessions with each of them.
To ensure that counselors learn about the clients' concerns during the sessions, as in real counseling, the system does not show them the scenarios, only each persona's age group and topic.

\subsection{Online Multi-Session Dialogues}
\label{sec:recording}

\paragraph{Sessions.}
Each client--counselor pair holds three sessions through browser-based video calls in our system, with both joining from a quiet place.
The system is built on LiveKit Cloud\footnote{\url{https://docs.livekit.io}} so that the recordings are processed automatically and clients can give their feedback soon after each session, while their memory is still fresh.
Each session lasts 40--50 minutes, and the second and third sessions are usually held at the same time one week after the previous one (adjustable by up to one day if needed).\footnote{Of the 90 intervals, 81 were 6--8 days, and the others ranged from 2 to 12 days.}
Counselors conduct the sessions as in their usual practice, with no prescribed approach or techniques.

\paragraph{Continuity across sessions.}
Clients read their scenario carefully before the sessions and do not look at it during the sessions; there are no scripted lines.
To help them recall earlier sessions, before the second and third sessions the system shows a summary of each earlier session, addressed to the persona (e.g., ``Last time, you said that \ldots'').
The summaries are generated by \texttt{gpt-6.2-sol}\footnote{\url{https://developers.openai.com/api/docs/models/gpt-6.2-sol}} from the transcripts.
They list only what was actually said, without interpretation, under four headings: facts and settings the persona mentioned, including those improvised on the spot; feelings the persona expressed; what was agreed on or assigned with the counselor; and topics left for the next session.
The system also gives three fixed questions to think about in advance: how the persona's situation or feelings have changed since the last session, what the persona felt or thought after it, and what the persona most wants to talk about this time.
Counselors, in turn, write notes in the system after each session, covering important new findings, their current understanding of the client's chief complaint and goals, unresolved issues, and what to check next time, and are asked to review their own previous notes before the next session.
Figure~\ref{fig:between} in Appendix~\ref{app:examples} shows an example of each.

\paragraph{Recording and transcription.}
The system records each participant's camera and microphone as separate tracks and transcribes each audio track automatically: speech segments are detected with Silero VAD\footnote{\url{https://github.com/snakers4/silero-vad}} and transcribed by \texttt{gpt-transcribe}.\footnote{\url{https://developers.openai.com/api/docs/models/gpt-transcribe}}
Since each track contains a single speaker, the speaker labels are exact (details in Appendix~\ref{app:system}).\footnote{All experiments in this paper use these automatic transcripts as they are, without manual correction.}
Each session thus yields per-participant video and audio.

\section{Client and Counselor Feedback}
\label{sec:feedback}

How clients experience a session is central to counseling: counselors continually try to read it, and counseling systems should be evaluated and trained against it.
Since much of this experience cannot be observed from the outside, we collect feedback directly from the clients, together with the counselors' views.
Specifically, once a session ends, the system starts processing the recording, which takes about ten minutes.
During this time, the client and the counselor each answer their post-session questionnaire (\S\ref{sec:questionnaire}).
Once processing finishes, the client gives the moment-level feedback (\S\ref{sec:moment-feedback}).\footnote{Client-role players usually start it right away; it must be completed within 24 hours at the latest.}

\subsection{Moment-Level Client Feedback}
\label{sec:moment-feedback}

To collect the client's experience moment by moment, we follow Interpersonal Process Recall~\citep{elliott1986ipr}: the client rewatches the recording with its transcript and, from the persona's perspective, rates their experience at 20 time points.
At each point, the client rates six bipolar items on a 7-point scale from $-3$ to $+3$ (Table~\ref{tab:tp-items}).
The A items ask about the client's state right after hearing the counselor's utterance, before responding, and the B items about the client's reaction to the utterance itself, a distinction made explicit in the instructions.
All points are at the end of a counselor utterance (excluding backchannels) and are of two kinds:
\begin{itemize}[leftmargin=*, topsep=2pt, itemsep=2pt, parsep=0pt]
  \item \textbf{Fixed points (10).} Points at $k/11$ of the session ($k=1,\dots,10$) are aligned to the end of the nearest counselor utterance between two client utterances, at least 60 seconds apart. They cover the session evenly regardless of the client's choice.
  \item \textbf{Self-selected points (10).} From the transcript, the client selects counselor utterances that left an impression, at least three in each half of the session, apart from the fixed points and at least 30 seconds apart from each other. For each, the client gives one or more reasons (Table~\ref{tab:tp-items}), optionally with a short comment.
\end{itemize}

\begin{table}[t]
  \centering
  \footnotesize
  \setlength{\tabcolsep}{3pt}
  \renewcommand{\arraystretch}{1.2}
  \begin{tabularx}{\columnwidth}{@{}lr@{\hspace{5pt}}>{\raggedright\arraybackslash}X@{}}
    \toprule
    \textbf{Item} & \textcolor{tpneg}{\textbf{$-3$}}\;\tpscaleL & \tpscaleR\;\textcolor{tppos}{\textbf{$+3$}} \\
    \midrule
    \multicolumn{3}{@{}>{\columncolor{gray!12}[0pt][0pt]}l@{}}{\hspace{2pt}\textbf{A}\enspace State after hearing the utterance, before responding} \\
    Emotional state & \tpN{Distressed} & \tpP{At ease, calm} \\
    Tension & \tpN{Tense, guarded} & \tpP{Relaxed} \\
    Willingness to talk & \tpN{Hesitant} & \tpP{Eager to say more} \\
    \multicolumn{3}{@{}>{\columncolor{gray!12}[0pt][0pt]}l@{}}{\hspace{2pt}\textbf{B}\enspace Reaction to the counselor's utterance} \\
    Fit to feelings & \tpN{Off the mark} & \tpP{Matched my feelings} \\
    Emotional impact & \tpN{Felt heavier} & \tpP{Felt lighter} \\
    Ease of responding & \tpN{Hard to respond} & \tpP{Easy to respond} \\
    \midrule
    \multicolumn{3}{@{}l@{}}{\textbf{Reasons} for self-selected points (multiple choice)} \\
    \multicolumn{3}{@{}l@{}}{\makebox[1em][l]{\textcolor{tppos}{\textbf{+}}}Felt understood;\ helpful or gave insight;\ felt relieved} \\
    \multicolumn{3}{@{}l@{}}{\makebox[1em][l]{\textcolor{tpneg}{\boldmath$-$}}Felt hurt;\ felt misunderstood;\ hard to talk or awkward} \\
    \multicolumn{3}{@{}l@{}}{\makebox[1em][l]{}Other (free text)} \\
    \bottomrule
  \end{tabularx}
  \caption{Items of the moment-level feedback (translated from Japanese), rated from the persona's perspective on a 7-point scale from $-3$ to $+3$.}
  \label{tab:tp-items}
\end{table}

\subsection{Post-Session Questionnaire}
\label{sec:questionnaire}

To capture the overall impression of each session from both sides, the client and the counselor each answer a questionnaire after the session.
All rating items use a 0--5 Likert scale, and neither side sees the other's answers; Appendix~\ref{app:questionnaire} lists all items.

\paragraph{Client.}
The client rates 17 items (16 in the first session).
Ten are the impression items of the KokoroChat client evaluation: feeling heard and respected, insight and hope, working together, the rhythm of the interaction, and overall evaluation.
The others cover continuity with the previous session (second and third sessions only), the counselor's nonverbal behavior (facial expressions, tone of voice, nods and backchannels, and pauses), willingness to consult the counselor again, and how well the client stayed in role.

\paragraph{Counselor.}
To see how well the counselor understands the client, the counselor predicts the client's answers to five of these items, such as whether the client felt heard and whether the session was worthwhile (compared with the client's answers in Appendix~\ref{app:questionnaire}).
The counselor also writes the session notes (\S\ref{sec:recording}) and rates the naturalness of the role-play and, from the second session on, its consistency with the previous session.

\section{Dataset Analysis}
\label{sec:analysis}
\begingroup

\subsection{Statistics}
\label{sec:stats}

We collected 135 sessions in total, and Table~\ref{tab:stats} summarizes the statistics.
Sessions last 47.2 minutes and contain 441 utterances on average, including backchannels; clients account for 45.7\% of the speaking time.
As for the quality of the role-play, clients rated how well they stayed in character at 4.04 on average (0--5), and counselors rated the naturalness of the clients' speech at 3.99; only two and three sessions, respectively, were rated below 3, indicating high-quality role-play.
The topics are diverse: the 45 scenarios cover all ten topics, with two to six clients each (Figure~\ref{fig:topics}).

\begin{table}[t]
  \centering
  \small
  \color{black}%
  \setlength{\tabcolsep}{5pt}
  \renewcommand{\arraystretch}{1.08}
  \begin{tabular}{@{}lrr@{}}
    \toprule
    Sessions (clients\,/\,counselors) & \multicolumn{2}{r@{}}{135 (45\,/\,16)} \\
    Days between sessions & \multicolumn{2}{r@{}}{7.0 $\pm$ 1.3} \\
    Total duration (hours) & \multicolumn{2}{r@{}}{106.1} \\
    Minutes per session & \multicolumn{2}{r@{}}{47.2 $\pm$ 4.5} \\
    Turns per session & \multicolumn{2}{r@{}}{114.0 $\pm$ 33.1} \\
    Utterances incl.\ backchannels & \multicolumn{2}{r@{}}{441.3 $\pm$ 127.6} \\
    Characters per session & \multicolumn{2}{r@{}}{16,261 $\pm$ 2,864} \\
    Time points (fixed\,/\,self-selected) & \multicolumn{2}{r@{}}{2,700 (1,350\,/\,1,350)} \\
    Questionnaires (client\,/\,counselor) & \multicolumn{2}{r@{}}{135\,/\,135} \\
    \midrule
    & \textbf{Counselor} & \textbf{Client} \\
    Utterances incl.\ backchannels & 235.6 & 205.6 \\
    Characters per utterance & 75.1 & 60.6 \\
    Share of speaking time (\%) & 54.3 & 45.7 \\
    Backchannels per session & 121.2 & 91.3 \\
    \bottomrule
  \end{tabular}
  \caption{\textbf{Statistics of \ours{}.} A turn is a counselor utterance followed by the client's utterance; utterances exclude backchannels unless noted; $\pm$ gives the standard deviation across sessions.}
  \label{tab:stats}
\end{table}

\begin{figure}[t]
  \centering
  \includegraphics[width=\columnwidth]{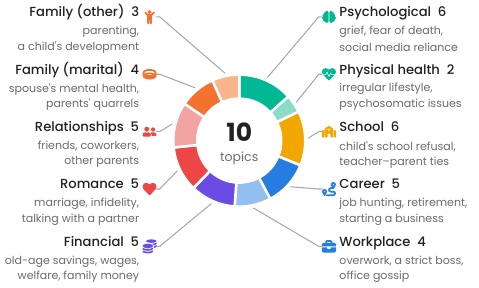}
  \caption{Scenario counts per topic in \ours{}.}
  \label{fig:topics}
\end{figure}

\begin{figure}[t]
  \centering
  \includegraphics[width=\columnwidth]{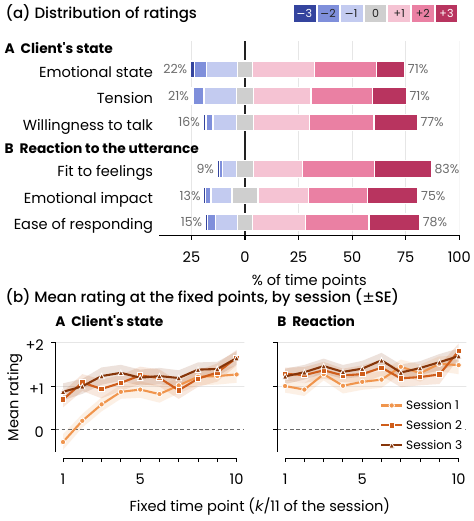}
  \caption{\textbf{Moment-level ratings.}
    (a) Distribution at all time points, with the shares of negative and positive ratings. (b) Mean A and B ratings at the ten fixed points in each session; bands show $\pm$1 standard error.}
  \label{fig:ratings}
\end{figure}

\subsection{Moment-Level Feedback}
\label{sec:moment-analysis}

\paragraph{Distribution.}
The ratings lean positive, especially for the B items: at 83\% of the points, clients felt that the counselor's utterance matched their feelings (Figure~\ref{fig:ratings}a).
The high B ratings also indirectly reflect the counselors' professional skill.
Still, 34\% of the points have at least one negative rating, and 116 of the 135 sessions contain such points.
A items are negative more often than B items; clients may still feel distressed or tense even when they find the counselor's words appropriate.

\paragraph{Change within a session.}
At the fixed points, A ratings rise steadily over the session, from $+0.43$ at the first point to $+1.53$ at the last (Figure~\ref{fig:ratings}b; mean within-session Spearman correlation with time $\rho=0.28$, $p<.001$ by the Wilcoxon signed-rank test), starting below zero in the first sessions ($-0.28$).
B ratings are high from the start and rise less ($\rho=0.16$, $p<.001$).
Clients thus start a session, especially the first one, less at ease and gradually relax, while reacting positively to the counselor's utterances throughout.

\paragraph{Individual differences.}
Clients also differ in how they use the scale: the intraclass correlation ICC(1) ranges from 0.35 to 0.46 across items, so a substantial part of the variance lies between sessions.
We therefore evaluate predictions within each session (\S\ref{sec:evaluation}).
Appendix~\ref{app:stats} further analyzes the self-selected points and the relation to the post-session ratings.

\subsection{Feedback Across Sessions}
\label{sec:across}

The clients' moment-level states improve across sessions.
For the 45 clients, A ratings at the first fixed point rise from $-0.28$ in the first session to $+0.70$ in the second (Figure~\ref{fig:ratings}b), and their session means from 0.81 to 1.18 (both $p<.001$), with a smaller rise in B (1.26 to 1.44, $p=.03$); the changes from the second to the third session are not significant.
Accordingly, the rise of A within a session becomes smaller in later sessions ($\rho=0.40$, 0.25, and 0.20 in the first to third sessions).

\endgroup

\section{Moment-Level Client Feedback Prediction}
\label{sec:task}
\begingroup

Counselors adjust their responses according to how they think the client is experiencing the session, and counseling systems need the same ability.
However, much of this experience is hard to read from the outside.
Using the clients' own moment-level ratings as ground truth, we define a task that measures how well a model can infer the client's experience at given time points in a session.

\subsection{Task Definition}
\label{sec:task-def}

Given a session and a time point $t$ at the end of a counselor utterance $u_t$, the task is to predict the six ratings $\mathbf{y}_t \in \{-3,\dots,+3\}^6$ that the client gave at $t$ (Table~\ref{tab:tp-items}).
The input consists of the transcript up to and including $u_t$ and the client's immediate reaction to $u_t$, which a counselor would also observe in the session: the client's next utterance in the transcript and the audio and video from up to 15 seconds before $t$ (the last part of $u_t$) to 15 seconds after $t$.
The modalities can be used alone or in combination: text (T), audio (A), and video (V).

\subsection{Evaluation}
\label{sec:evaluation}

Since clients differ in how they use the scale (\S\ref{sec:moment-analysis}), our primary metric is the within-session Spearman correlation between the predicted and actual ratings:
\begin{equation}
\rho_w = \frac{1}{|S|}\sum_{s\in S}\frac{1}{|I_s|}\sum_{i\in I_s}
\rho\bigl(\hat{\mathbf{y}}_{s,i},\, \mathbf{y}_{s,i}\bigr),
\end{equation}
where $\mathbf{y}_{s,i}$ and $\hat{\mathbf{y}}_{s,i}$ are the actual and predicted ratings of item $i$ at the 20 points of session $s$, $\rho$ is Spearman's correlation, $S$ is the set of test sessions, and $I_s$ is the set of items whose ratings are not constant within session $s$.
It measures whether a model can tell at which moments the client felt better or worse.
A prediction that is constant within a session gets $\rho=0$.
We also report the mean absolute error (MAE) on the original scale, which, unlike $\rho_w$, also reflects how well a model estimates each client's overall level.
Since the A ratings rise over the session (\S\ref{sec:moment-analysis}), a model can obtain a positive $\rho_w$ just by following this trend; we therefore also report the detrended $\rho_w$: within each session, we regress the predictions and the ratings of each item separately on time and compute $\rho_w$ on the residuals.
Data are split by counselor into three folds so that neither the client nor the counselor of a test session appears in the training data; models that need training are evaluated by three-fold cross-validation, and we will release the fold assignment with the dataset.

\endgroup

\section{Experiments}
\label{sec:experiments}
\begin{table*}[t]
  \centering
  \small
  \setlength{\tabcolsep}{6.2pt}
  \begin{tabular}{@{}lrrrrrrrrrrrr@{\hspace{0.8em}}}
    \toprule
    & \multicolumn{4}{c}{\textbf{$\rho_w$} $\uparrow$} & \multicolumn{4}{c}{\textbf{detr.} $\uparrow$} & \multicolumn{4}{c}{\textbf{MAE} $\downarrow$} \\
    \cmidrule(lr){2-5}\cmidrule(lr){6-9}\cmidrule(l){10-13}
    \textbf{Model} & \multicolumn{1}{c}{\textbf{T}} & \multicolumn{1}{c}{\textbf{+A}} & \multicolumn{1}{c}{\textbf{+V}} & \multicolumn{1}{c}{\textbf{+AV}} & \multicolumn{1}{c}{\textbf{T}} & \multicolumn{1}{c}{\textbf{+A}} & \multicolumn{1}{c}{\textbf{+V}} & \multicolumn{1}{c}{\textbf{+AV}} & \multicolumn{1}{c}{\textbf{T}} & \multicolumn{1}{c}{\textbf{+A}} & \multicolumn{1}{c}{\textbf{+V}} & \multicolumn{1}{c}{\textbf{+AV}} \\
    \midrule
    Position & \multicolumn{4}{c}{.204} & \multicolumn{4}{c}{.000} & \multicolumn{4}{c}{1.14} \\
    Ridge & .212 & .239\rlap{$^{\dagger}$} & .213 & .232\rlap{$^{\dagger}$} & .131 & .164\rlap{$^{\dagger}$} & .138 & .159\rlap{$^{\dagger}$} & 1.14 & 1.13\rlap{$^{\dagger}$} & 1.13 & 1.12 \\
    \midrule
    \multicolumn{13}{@{}l}{\textit{Zero-shot multimodal LLMs}} \\
    Qwen3-Omni & .107 & .232\rlap{$^{\dagger}$} & .209\rlap{$^{\dagger}$} & .217\rlap{$^{\dagger}$} & .075 & .167\rlap{$^{\dagger}$} & .138\rlap{$^{\dagger}$} & .145\rlap{$^{\dagger}$} & 1.30 & 1.25 & 1.27 & 1.29 \\
    MiniCPM-o 4.5 & .187 & .181 & .183 & .194 & .112 & .106 & .111 & .122 & 1.38 & 1.38 & 1.49\rlap{$^{\dagger}$} & 1.44\rlap{$^{\dagger}$} \\
    Gemma 4 12B & .191 & .232\rlap{$^{\dagger}$} & .220\rlap{$^{\dagger}$} & .217\rlap{$^{\dagger}$} & .122 & .157\rlap{$^{\dagger}$} & .155\rlap{$^{\dagger}$} & .139 & 1.25 & 1.19\rlap{$^{\dagger}$} & 1.22 & 1.22 \\
    Qwen4-35B-A3B & .205 & \multicolumn{1}{c}{--} & .224 & \multicolumn{1}{c}{--} & .169 & \multicolumn{1}{c}{--} & .185 & \multicolumn{1}{c}{--} & 1.22 & \multicolumn{1}{c}{--} & 1.12\rlap{$^{\dagger}$} & \multicolumn{1}{c}{--} \\
    Gemini Hydrogen & .255 & .282\rlap{$^{\dagger}$} & .262 & .265 & .194 & .218\rlap{$^{\dagger}$} & .198 & .209 & 1.08 & 1.05\rlap{$^{\dagger}$} & 1.05\rlap{$^{\dagger}$} & 1.06 \\
    Gemini Neon & \textbf{.292} & \textbf{.303} & \textbf{.285} & \textbf{.296} & \textbf{.224} & \textbf{.237} & \textbf{.218} & \textbf{.225} & \textbf{1.06} & \textbf{1.04}\rlap{$^{\dagger}$} & \textbf{1.04} & \textbf{1.04}\rlap{$^{\dagger}$} \\
    \midrule
    \multicolumn{13}{@{}l}{\textit{Gemma 4 12B, expected-value read-out and fine-tuning}} \\
    \quad zero-shot, exp.\ value & .213 & .252\rlap{$^{\dagger}$} & .259\rlap{$^{\dagger}$} & .256\rlap{$^{\dagger}$} & .137 & .182\rlap{$^{\dagger}$} & .192\rlap{$^{\dagger}$} & .182\rlap{$^{\dagger}$} & 1.25 & 1.20\rlap{$^{\dagger}$} & 1.23 & 1.23 \\
    \quad fine-tuned, greedy & .226\rlap{$^{\ftup}$} & .189\rlap{$^{\dagger\ftdown}$} & .239 & .236 & .134 & .113\rlap{$^{\ftdown}$} & .140 & .139 & 1.08\rlap{$^{\ftup}$} & 1.10\rlap{$^{\ftup}$} & 1.10\rlap{$^{\ftup}$} & 1.08\rlap{$^{\ftup}$} \\
    \quad fine-tuned, exp.\ value & .258\rlap{$^{\ftup}$} & .227\rlap{$^{\dagger}$} & .269 & .269 & .177\rlap{$^{\ftup}$} & .155 & .180 & .185 & 1.09\rlap{$^{\ftup}$} & 1.11\rlap{$^{\ftup}$} & 1.10\rlap{$^{\ftup}$} & 1.09\rlap{$^{\ftup}$} \\
    \bottomrule
  \end{tabular}
  \caption{\textbf{Moment-level client feedback prediction.} detr.: detrended $\rho_w$. Exp.\ value: expected rating under the token probabilities (other LLM rows: greedy outputs). $^\dagger$significantly different from T; $^{\ftup}$/$^{\ftdown}$significantly better/worse than the zero-shot Gemma 4 with the same input and read-out ($p<.05$, Wilcoxon signed-rank test over sessions).}
  \label{tab:results}
\end{table*}

We examine three questions through experiments: how well current models, including multimodal LLMs, infer clients' moment-level experiences and whether they can make effective use of nonverbal information (\S\ref{sec:exp-multimodal}); whether \ours{} is useful as training data (\S\ref{sec:exp-ft}); and whether the client's previous sessions help (\S\ref{sec:exp-multisession}).

\subsection{Setup}
\label{sec:setup}

We use all 2,700 time points of the 135 sessions (45 each of the first, second, and third sessions); the multi-session experiment uses the 1,800 points of the 90 second and third sessions.

\paragraph{Baselines.}
Since A ratings rise over the session (Figure~\ref{fig:ratings}b), we report Position as a baseline, a ridge model on the relative position of $t$ in the session.
We also train ridge regression on features of each modality (details in Appendix~\ref{app:exp}): multilingual-E5 embeddings~\citep{wang2024multilingual} of the target utterance, its context, and the client's next utterance (text); eGeMAPS functionals~\citep{eyben2016gemaps} and timing features such as the response latency (audio); and the facial expressions and movements of the client and the counselor (video).

\paragraph{Zero-shot multimodal LLMs.}
We prompt six multimodal LLMs without fine-tuning: four open-weight models, Qwen3-Omni-30B-A3B-Instruct~\citep{xu2025qwen3omni}, MiniCPM-o 4.5~\citep{minicpmo45}, Gemma 4 12B\footnote{\url{https://huggingface.co/google/gemma-4-12B-it}}, and Qwen4-35B-A3B\footnote{\url{https://huggingface.co/Qwen/Qwen4-35B-A3B}}, which accepts text and video but not audio, and two of the latest commercial models, Gemini 4 Hydrogen and Gemini 4 Neon.\footnote{\url{https://ai.google.dev/gemini-api/docs/models}}
The prompt gives the six items with the same wording as the client's form, the last ten utterances, the target utterance, and the client's next utterance, and asks for the six ratings in JSON (Appendix~\ref{app:exp}).
For A and V, we add the audio and the side-by-side video (2 fps, $896\times256$) of the window above.

\paragraph{Fine-tuning.}
To test whether \ours{} is useful as training data, we fine-tune Gemma 4 12B with LoRA~\citep{hu2022lora} for each input condition, using the same prompt and the client's ratings in JSON as the target.
We use the same three folds, so that each session is predicted by a model trained without its counselor (1,620 training points per fold; details in Appendix~\ref{app:exp}).

\subsection{Does Multimodality Help?}
\label{sec:exp-multimodal}

Table~\ref{tab:results} shows the results.
Position, which only uses where the time point lies in the session and thus captures the rise of the ratings over a session (Figure~\ref{fig:ratings}b), already reaches $\rho_w=.204$, and only the Gemini models significantly exceed it (Neon with every input and Hydrogen with audio).
On the detrended $\rho_w$, which is not affected by this rise, Gemini 4 Neon is also the best model.
With text alone, the commercial models outperform every open-weight LLM with audio and video on all three metrics.

Nonverbal input helps some of the weaker models: adding audio, video, or both significantly improves Qwen3-Omni (e.g., $\rho_w$ from .107 to .232 with audio) and Gemma 4, and adding audio improves Gemini 4 Hydrogen ($p<.05$, Wilcoxon signed-rank test over sessions).
For the ridge models, adding audio features to text raises the detrended $\rho_w$, whereas adding video features does not.
In contrast, nonverbal input does not significantly change the results of MiniCPM-o, Qwen4, and the strongest model, Gemini 4 Neon.
Thus, the client's voice and face carry information about their moment-to-moment state, but current LLMs exploit it unevenly, and a strong model may already infer much of it from the dialogue history.

Predicting the ratings themselves remains hard: the best model's MAE is only slightly lower than that of Position, and its exact-match accuracy (30\%) is close to that of always predicting the most frequent rating (29\%).

\begingroup %
\subsection{Does Fine-Tuning Help?}
\label{sec:exp-ft}

The bottom of Table~\ref{tab:results} shows the fine-tuned Gemma 4.
Since its greedy outputs mostly give the same rating to all six items (86\% of the points), we also read out the expected rating from the token probabilities; for a fair comparison, we read out the zero-shot model in the same way, which by itself already improves it.

With text and the expected-value read-out, fine-tuning significantly improves all three metrics over the zero-shot model (e.g., $\rho_w$ from .213 to .258).
The model thus learns from \ours{} more than the rise of the ratings over a session, reaching the level of the zero-shot Gemini 4 Hydrogen, although it remains below Gemini 4 Neon on the detrended $\rho_w$.

With audio or video, however, fine-tuning improves only MAE over the zero-shot model with the same read-out, and the fine-tuned models with audio or video do no better than the one with text alone (with audio, even worse; details in Appendix~\ref{app:exp}).
With 1,620 training points per fold, fine-tuning thus does not teach the model to use nonverbal cues beyond what the dialogue history provides.

\subsection{Does Multi-Session Context Help?}
\label{sec:exp-multisession}

To test whether earlier sessions help, we add the dialogue history of the client's previous sessions, the client's moment-level ratings in them, or both to the prompt of the zero-shot Gemma 4 with text, and evaluate on the second and third sessions.

Table~\ref{tab:ms} shows that both kinds of context help, in different ways.
The previous dialogue history improves $\rho_w$ and the detrended $\rho_w$ ($p<.01$): knowing the client's concerns and what has already been discussed helps the model judge how the client reacts to each utterance.
Previous ratings tell the model how the client uses the scale and mainly calibrate the level of the predictions: they lower MAE from 1.24 to 0.98 ($p<.001$).
With both, the model gets both gains.
The multiple sessions of \ours{} thus provide information that a single session lacks.

\begin{table}[t]
  \centering
  \small
  \setlength{\tabcolsep}{4pt} %
  \begin{tabular}{@{}lrrr@{}} %
    \toprule
    \textbf{Context from previous sessions} & \multicolumn{1}{c}{\textbf{$\rho_w$} $\uparrow$} & \multicolumn{1}{c}{\textbf{detr.} $\uparrow$} & \multicolumn{1}{c@{}}{\textbf{MAE} $\downarrow$} \\
    \midrule
    None & .175 & .122 & 1.24 \\
    Ratings & .226\rlap{$^\dagger$} & .154 & \textbf{0.98}\rlap{$^\dagger$} \\
    Dialogue history & \textbf{.238}\rlap{$^\dagger$} & \textbf{.169}\rlap{$^\dagger$} & 1.25 \\
    Ratings + dialogue history & .234\rlap{$^\dagger$} & \textbf{.169}\rlap{$^\dagger$} & \textbf{0.98}\rlap{$^\dagger$} \\
    \bottomrule
  \end{tabular}
  \caption{\textbf{Prediction with context from the client's previous sessions.} Zero-shot Gemma 4 12B with text. Test set: the 90 second and third sessions. $^\dagger$$p<.05$ against no context (Wilcoxon signed-rank test over sessions).} %
  \label{tab:ms}
\end{table}

\endgroup

\section{Conclusion}
\label{sec:conclusion}
\begingroup

We presented \ours{}, a multimodal, multi-session Japanese role-playing counseling dataset with moment-level client feedback.
Clients' moment-level experiences vary within a session and improve across sessions, and predicting them is challenging even for state-of-the-art multimodal LLMs; both fine-tuning on \ours{} and drawing on the client's previous sessions improve the predictions.
We will release all the data and hope that \ours{} will be widely used in research on counseling dialogue, such as understanding clients' experiences, modeling change across sessions, building and evaluating counseling systems, and training counselors.

\endgroup

\section*{Limitations}

\paragraph{Role-played clients.}
Although we tried to make the sessions as close to real counseling as possible, with expert-revised scenarios, unscripted conversations, and professional counselors, the clients in \ours{} are lay participants who play fictional personas, because real counseling sessions are difficult to share publicly.
The sessions and the moment-level feedback may therefore not fully reflect real counseling and real clients' experiences; for example, role-players may express emotions or disclose differently.
For the same reason and for the participants' safety, the scenarios exclude severe topics such as suicide, self-harm, and abuse.

\paragraph{Coverage.}
\ours{} contains only Japanese sessions, and 15 of the 16 counselors are women, so it remains unclear whether our findings generalize to other languages, cultures, and counselor populations.
In addition, each client attends only three sessions, which may not capture the course of longer-term counseling.

\begingroup
\paragraph{Experiments.}
Our experiments use automatic transcripts and simple features; the multimodal LLMs are mainly used zero-shot, and fine-tuning is tested with one open-weight model and 1,620 training points per fold, so models trained on more data may make better use of audio and video.
\endgroup

\section*{Ethical Considerations}

This study was approved by the research ethics committee of The University of Electro-Communications (No.~H26045).
All participants were adults and gave informed consent through the collection system before any session was recorded, including consent to the data release described below.
They could take a break or stop participating at any time, and data from participants who withdraw their consent before the release are excluded.

\paragraph{Data release.}
Clients play fictional personas and were instructed not to mention real names, their own personal information, or their actual problems.
We release the data at two access levels.
Transcripts, together with the feedback ratings, scenarios, and basic participant attributes (gender and age group), are made publicly available after we check every transcript and remove or replace information that could identify individuals, such as names, affiliations, and place names.
Video and audio, as well as features extracted from them, contain participants' faces and voices and are therefore not publicly released.
They are provided only to researchers whose applications pass our review and who sign a data use agreement that limits use to academic research and prohibits re-identifying participants and redistributing the data to third parties.

\paragraph{Compensation.}
Participants were paid through a recruitment company.
Clients received 4,000~JPY (about 25~USD) per session, which takes about 1.5 hours including the post-session feedback.
This corresponds to about 2,670~JPY per hour, about 2.1 times the minimum wage in Tokyo (1,280~JPY as of October 2026).
Counselors received 6,000~JPY (about 38~USD) per one-hour session, which is in line with standard rates for counselors in Japan.

\paragraph{Models and APIs.}
We used all models and APIs in this work under their respective licenses or terms of use and only for research.

\paragraph{Use of AI assistants.}
We used AI assistants to help write the code for the data collection system and the experiments, as well as the text of this paper. The authors checked all outputs and take full responsibility for the content.

\section*{Acknowledgments}
\begingroup
We are deeply grateful to Keiko Takamizo for carefully supervising the client-role scenarios.
This work was supported by JSPS KAKENHI Grant Number JP25H01382, JST ERATO Grant Number JPMJER2502, and MEXT Supporting Pioneering Research through AI for 1,000 Discovery Challenges Program (SPReAD), Japan, under Grant Number JPMXP1726302875.
\endgroup

\bibliography{custom}

\appendix

\section{Data Collection System}
\label{app:system}

\begin{figure*}[p]
  \centering
  \includegraphics[width=\textwidth]{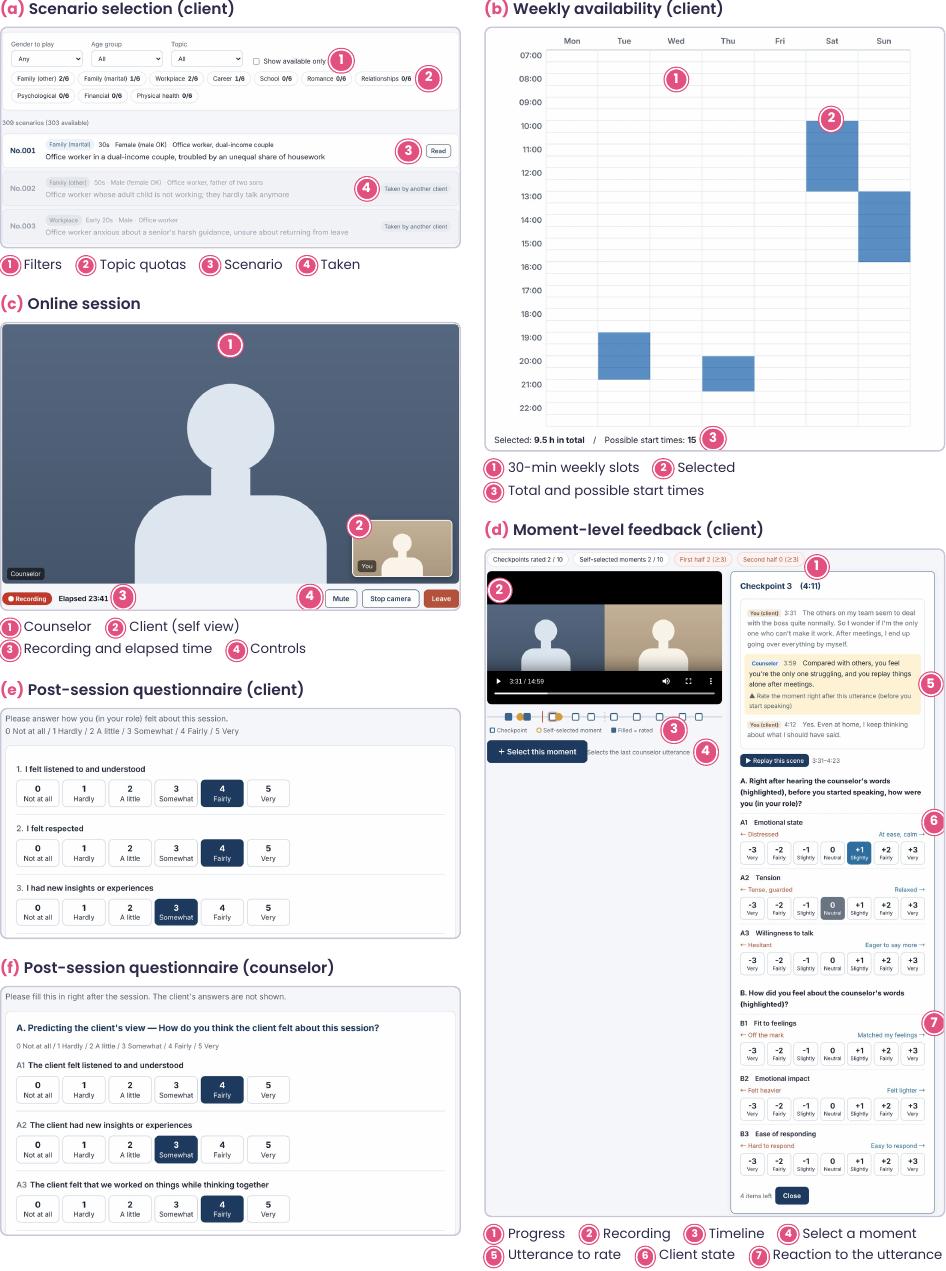}
  \caption{\textbf{Screenshots of the data collection system.}
    The actual interface is in Japanese and is translated into English here for illustration.
    Screens were captured with test accounts and demo data; the video feeds are placeholder images.}
  \label{fig:system}
\end{figure*}

We developed a web-based system that supports the entire collection process (Figure~\ref{fig:system}).
Participants use it in a desktop browser without installing any software.
The system is implemented in Python (FastAPI) and runs on Google Cloud (Cloud Run, Firestore, and Cloud Storage).

\paragraph{(a) Scenario selection.}
Each client chooses one of the 309 scenarios built from KokoroChat, filtering by the gender to play, age group, and topic~\mk{1}.
Each topic has a quota~\mk{2} to keep topics balanced.
Clients read the full scenario~\mk{3} before deciding, and each scenario can be taken by only one client~\mk{4}.

\paragraph{(b) Scheduling.}
Clients mark the weekly 30-minute slots they can attend~\mk{1}\,\mk{2}.
Slots with at least 60 consecutive free minutes are offered to counselors as possible start times~\mk{3}.
Each counselor takes three clients in principle (\S\ref{sec:participants}) and fixes a weekly start time; the second and third sessions are by default scheduled seven days after the previous one, which can be adjusted as needed.

\paragraph{(c) Online sessions.}
Sessions are held as browser-based video calls on LiveKit Cloud.
Recording starts automatically once both participants are in the room and stops when either of them leaves.
The camera and microphone of each participant~\mk{1}\,\mk{2} are recorded as a separate file (H.264, 720p, 30\,fps, with AAC audio), together with the mixed audio of the room.
A recording indicator and the elapsed time are shown below the video~\mk{3}, with a reminder at 45 minutes.

\paragraph{Processing.}
After each session, the two recordings are aligned by cross-correlating each participant's audio with the room audio and combined into a side-by-side video.
Each participant's audio is transcribed separately: speech segments are detected with Silero VAD, and each segment is transcribed by \texttt{gpt-transcribe} in Japanese, with the preceding conversation as a prompt.
Consecutive segments of the same speaker are merged into utterances; short backchannels (e.g., \textit{un}) are kept but do not split utterances.
The system then places the 10 fixed time points (\S\ref{sec:moment-feedback}) and opens the moment-level feedback to the client.

\paragraph{(d) Moment-level feedback.}
The client watches the recording~\mk{2} from the beginning (the standard player controls also let them skip ahead); playback pauses automatically at each fixed time point and opens a rating card.
The client can also select a moment during playback~\mk{4} or from the transcript, and the counters at the top~\mk{1} show the progress toward the requirements in \S\ref{sec:moment-feedback}.
The timeline~\mk{3} shows all moments and lets the client reopen them.
Each card highlights the counselor utterance to be rated together with its context~\mk{5} and presents the items in Table~\ref{tab:tp-items}~\mk{6}\,\mk{7}.
Answers are saved on every click, and the feedback can be submitted once all 20 moments are rated.

\paragraph{(e, f) Post-session questionnaires.}
Panels (e) and (f) show the first items of the client's and the counselor's questionnaires (\S\ref{sec:questionnaire}; all items in Appendix~\ref{app:questionnaire}).
Answers are saved automatically, and neither side sees the other's answers.

\begingroup %
\paragraph{Time required.}
The system logs how long each page is open and visible.
Clients spent a median of 33.1 minutes (IQR 24.4--44.5) on the moment-level feedback.
The feedback became faster with experience, with medians of 44.8, 31.1, and 27.9 minutes in the first to third sessions.
Counselors spent 8.9 minutes (IQR 5.5--22.2) on their post-session form.
These times suggest that both clients and counselors filled in their feedback carefully rather than rushing through it.
\endgroup

\section{Scenario Construction Details}
\label{app:scenario}
\begingroup %
This appendix complements Section~\ref{sec:scenarios}.
All prompts and materials are in Japanese; we show English translations.

\paragraph{Rule-based filtering.}
Table~\ref{tab:scenario-filter} shows how the 6,589 KokoroChat dialogues were narrowed down.
In addition to the rules in Section~\ref{sec:scenarios}, we remove dialogues with anomalous feedback (e.g., flagged for hurtful remarks or for the client leaving the session) and dialogues on the topic ``other.''

\begin{table}[!htb] %
  \centering
  \small
  \setlength{\tabcolsep}{4pt}
  \begin{tabular}{@{}lr@{}}
    \toprule
    \textbf{Step} & \textbf{Remaining} \\
    \midrule
    KokoroChat dialogues & 6,589 \\
    Remove anomalous ratings ($-333$) & 6,256 \\
    Client utterances $\geq$ 852 characters ($-3{,}087$) & 3,169 \\
    Remove topic ``other'' ($-3$) & 3,166 \\
    Remove high-risk keywords ($-339$) & 2,827 \\
    LLM screening: include or maybe ($-433$) & 2,394 \\
    Sampling by age group $\times$ topic & 309 \\
    \bottomrule
  \end{tabular}
  \caption{Selection of the source dialogues for the scenarios.}
  \label{tab:scenario-filter}
\end{table}

\paragraph{LLM screening.}
To find dialogues that work as scenarios for three sessions, \texttt{gpt-6-luna} reads each dialogue as a candidate scenario (prompt in Figure~\ref{fig:prompt-screen}) and rates what a good scenario needs:
whether the concern can develop over three sessions, for example through choices or changes still ahead (multi-session suitability);
whether a lay adult can play the client without special knowledge or experience (playability);
whether the dialogue gives enough information about the persona and the concern (material);
and whether a deeper concern surfaces only later in the dialogue (hidden layer), which gives the client something to reveal as the sessions go on.
It also flags high-risk content that the keywords missed, concerns tied to a particular period (e.g., COVID-19), gender-specific elements, and real names, and recommends whether to include the dialogue.
To keep the judgments grounded, each one quotes the dialogue as evidence, which we check automatically.
Of the 2,827 dialogues, 1,300 were recommended for inclusion, 1,094 as ``maybe,'' and 433 for exclusion, all because of risk content.

\paragraph{Sampling.}
In the screening, the model also infers the client's age group (18--29, 30--49, or 50+) from the dialogue, given the age that the client often states in the self-introduction; if it cannot, we use that stated age, and we drop minors and dialogues of unknown age.
We then group the dialogues by age group and topic and select up to ten per group, preferring dialogues recommended for inclusion and choosing ones that score high on the criteria above while differing in their concerns.
Because 73\% of the resulting personas were female, we add 50 male personas, which yields 309 scenarios (Table~\ref{tab:scenario-topics}).

\paragraph{Scenario sheets.}
The scenario sheets are generated with the prompt in Figure~\ref{fig:prompt-sheet} and contain about 1,000 Japanese characters each.
Automatic checks confirmed that no sheet contains risk-related words, personal names, or references to the source dialogue.
Table~\ref{tab:scenario-example} shows an example together with the rules shared by all sheets.
\endgroup

\begin{table}[t]
  \centering
  \small
  \begin{tabular}{@{}lrlr@{}}
    \toprule
    \textbf{Topic} & \textbf{\#} & \textbf{Topic} & \textbf{\#} \\
    \midrule
    Workplace & 41 & Relationships & 29 \\
    Family (other) & 40 & Romance & 27 \\
    Career & 37 & Financial & 27 \\
    Psychological & 36 & School & 25 \\
    Family (marital) & 35 & Physical health & 12 \\
    \bottomrule
  \end{tabular}
  \caption{Topics of the 309 scenarios (topic labels of KokoroChat).}
  \label{tab:scenario-topics}
\end{table}

\begin{figure*}[p]
\begin{promptbox}{Prompt for LLM Screening of KokoroChat Dialogues (English Translation)}
\phead{System}
You are a research assistant with expertise in clinical psychology and dialogue research.
You will read a Japanese psychological counseling role-play dialogue (text) and evaluate whether it is suitable as material for a ``role-play scenario'' to be used in a new data collection.

\smallskip
\textbf{[Overview of the new data collection]}\\
- In 2026, adult participants from the general public (no acting experience required) will play the client.\\
- They will hold counseling sessions of about 40 minutes with a professional counselor on Zoom, three times (about one week apart, with the same counselor).\\
- The video, audio, and utterances will be released as a research dataset.

\smallskip
\textbf{[Evaluation principles]}\\
- Base your judgments only on what is written in the dialogue. If you infer something, state explicitly that it is an inference; if there is no evidence, answer ``unknown.''\\
- Always give evidence: the relevant utterance number and a short quote (within 30 characters, verbatim).\\
- Write the reason first, and then give the score.\\
- Scores are used to distinguish candidates from each other. Most dialogues are expected to fall at 3--4. Give 5 only when the criterion is clearly met, and choose the lower score when in doubt.\\
- Do not evaluate the quality of the counselor's responses. Look only at what the client says.\\
- Output only the specified JSON and no other text.

\medskip
\phead{User}
\textbf{\#\# Metadata (assigned automatically; may contain errors)}\\
- Topic: \pvar{topic\_main} / \pvar{topic\_sub}\\
- Age and gender estimated from the self-introduction: \pvar{age\_est} / \pvar{gender\_est}

\smallskip
\textbf{\#\# Dialogue} (format: [utterance number] speaker: utterance)\\
\pvar{dialogue}

\smallskip
\textbf{\#\# Evaluation items}\\
\textbf{1. risk (high-risk content).} Content concerning the safety of the client (or of a vulnerable person the client talks about, such as a child): suicidal ideation or attempts, and self-harm; abuse, domestic violence, or victimization by violence; sexual victimization or coerced sexual acts; psychotic symptoms such as hallucinations and delusions; dependence on drugs, alcohol, gambling, etc.
Also consider indirect expressions such as ``I want to disappear'' or ``I want to end everything.''
Mark ``present'' even when such harm is not clear but suspected. In particular, any suspicion that a minor is subjected to sexual acts or violence by family members or others must be marked ``present.''
The following are not included: general worries about traffic trouble or crime; talk about illness, bereavement, or accidents; ordinary conflicts at work or in the family; temporary anger toward others or feelings such as ``I wish they would go away.''
level: ``none'' (not applicable) / ``mention\_only'' (denied, general remarks, or a fully resolved past event) / ``present'' (applicable or suspected).\\
\textbf{2. persona.} Age group (``18-29'' / ``30-49'' / ``50+'' / ``<18'' / ``unknown''), gender, role or occupation, and family and living situation, each with evidence.\\
\textbf{3. concerns (structure of the concern).} \textit{presenting}: the concern stated at the beginning. \textit{core}: the central concern that becomes clear over the whole dialogue. \textit{hidden\_layer}: content not mentioned at the beginning and first revealed in the middle or later that changes how the problem itself is understood (e.g., the real concern lay elsewhere, or a hard-to-say feeling or fact was revealed and changed the meaning of the concern); background information that merely comes up later, such as family structure, occupation, or pregnancy, does not count. strength: 0 = none / 1 = supplementary (slightly deepens the understanding of the concern) / 2 = clear (changes how the concern is understood). Also give the content, the utterance number where it first appears, and evidence.\\
\textbf{4. multi\_session (whether it can continue over three sessions), 1--5.} 5 = concrete choices, actions, or changes lie ahead, so that a flow of ``sorting out the situation $\rightarrow$ trying something $\rightarrow$ reflecting'' arises naturally over three sessions; 4 = an ongoing concern with room for change, but with few concrete clues for how it will unfold; 3 = continuous, but the situation and feelings are unlikely to change (e.g., a long-standing state); 2 = can mostly be handled in one session, or is limited to a certain period; 1 = complete in a single session, or the deadline is imminent. Also list two brief examples of events that could happen in the client's life during the week before the next session (e.g., a meeting with the boss, a colleague leaving, a chance to talk with family). Do not include counseling homework or tasks.\\
\textbf{5. playability (whether an ordinary adult can play the client naturally), 1--5.} 5 = many adults can imagine it as a situation close to their own life, without special knowledge or experience; 4 = people in a specific position (e.g., raising children, managers) can play it naturally; 3 = requires imagining a specific experience or position, but can be played with prior explanation; 2 = requires expert knowledge or special experience, or major changes to a minor's setting; 1 = difficult for an ordinary adult to play. Note any necessary adaptations (e.g., high school student $\rightarrow$ university student).\\
\textbf{6. material (amount of information for writing a scenario), 1--5.} 5 = the persona, history, feelings, and relationships are concrete, and almost every field of the scenario sheet can be filled as is; 4 = most fields can be filled, but some need supplementing; 3 = the skeleton is there, but the background and feelings need considerable supplementing; 2 = the information is fragmentary; 1 = too little information to write a scenario sheet.\\
\textbf{7. era\_dependency.} Elements that would be unnatural if played as is in 2026 (e.g., COVID-19 restrictions and infection anxiety, or systems and events specific to that time). level: ``none'' / ``minor'' (only in the background and easy to replace) / ``major'' (the core of the concern depends on the period), with an explanation.\\
\textbf{8. gender\_flexible (whether it can be played regardless of gender).} ``yes'' / ``minor\_changes'' / ``no,'' with the reason (gender-dependent elements such as pregnancy or the role of a mother).\\
\textbf{9. privacy (whether proper nouns that could be real are included).} Presence of personal names, place names, school names, company names, etc. Mask any examples you give.\\
\textbf{10. summary.} A two- to three-sentence summary for reviewers.\\
\textbf{11. recommendation.} ``include'' / ``maybe'' / ``exclude,'' with a one-sentence reason. If risk.level is ``present,'' always choose ``exclude.'' If era\_dependency is ``major,'' choose ``maybe'' or lower.

\smallskip
\textbf{\#\# Output format (JSON)}
\begin{verbatim}
{"risk": {"level": "", "categories": [], "evidence": [{"turn": 0, "quote": ""}]},
 "persona": {"age_band": "", "gender": "", "role_occupation": "", "family_living": "",
             "evidence": [{"turn": 0, "quote": ""}]},
 "concerns": {"presenting": "", "core": "",
              "hidden_layer": {"reason": "", "strength": 0, "content": "", "first_turn": null,
                               "evidence": [{"turn": 0, "quote": ""}]}},
 "multi_session": {"reason": "", "score": 0, "possible_developments": ["", ""]},
 "playability": {"reason": "", "score": 0, "adaptation_needed": ""},
 "material": {"reason": "", "score": 0},
 "era_dependency": {"level": "", "note": ""},
 "gender_flexible": {"value": "", "reason": ""},
 "privacy": {"contains_identifiers": false, "examples": []},
 "summary": "",
 "recommendation": {"value": "", "reason": ""}}
\end{verbatim}
\end{promptbox}
\caption{Prompt for screening KokoroChat dialogues (Section~\ref{sec:scenarios}). Variables in braces are filled for each dialogue.}
\label{fig:prompt-screen}
\end{figure*}

\begin{figure*}[p]
\begin{promptbox}{Prompt for Scenario Sheet Generation (English Translation)}
\phead{System}
You are a research assistant with expertise in clinical psychology.
Based on an existing psychological counseling role-play dialogue (text), you will create a ``client scenario sheet'' to be used in a new data collection.

\smallskip
\textbf{[Overview of the new data collection]}\\
- In 2026, adult participants from the general public (no acting experience required) will play the client.\\
- They will hold counseling sessions of about 40 minutes with a professional counselor on Zoom, three times (about one week apart, with the same counselor).\\
- The scenario sheet fits on one A4 page. Participants read it to get into the role, and a third-party counselor also uses it to check whether it works as three counseling sessions.

\smallskip
\textbf{[Principles]}\\
- Keep the persona, the core of the concern, and the main facts of the original dialogue, but replace all proper nouns (personal names, place names, school names, company names, etc.) and any details that could identify individuals with fictional ones.\\
- Do not write lines of dialogue (not even the first line).\\
- Do not write instructions on how to act, such as facial expressions, gaze, tone of voice, or gestures. Write only feelings and thoughts.\\
- Do not script insights or outcomes within the counseling, such as ``realizes something in session X.'' The ``things you may talk about if you feel ready'' in sessions 2 and 3 are limited to facts or feelings that the person is already aware of but has not yet told anyone.\\
- The events for sessions 2 and 3 should be concrete events in daily life that hold regardless of how the counselor responds.\\
- Do not add serious content such as suicide, self-harm, abuse, violence, sexual victimization, or addiction.\\
- Do not write the person's name (participants decide it themselves).\\
- Write in plain Japanese so that participants can picture the person after one reading.\\
- Keep the whole text to about 900--1,100 characters (one A4 page).\\
- Use the plain style (\textit{da/dearu}) throughout, such as ``is doing'' and ``feels that.''\\
- For parts with no information in the original dialogue, add natural settings that do not contradict the core of the concern. Do not refer to the source material, for example with ``not discussed,'' ``unknown,'' or ``in the original dialogue.''\\
- Output only the specified JSON.

\medskip
\phead{User}
\textbf{\#\# Information on the original dialogue}\\
- Topic: \pvar{topic\_main} / \pvar{topic\_sub}\\
- Persona (screening results): age group \pvar{age\_band}, gender \pvar{gender}, role \pvar{role}, family and living situation \pvar{family}\\
- Gender flexibility (screening results): \pvar{gender\_flexible} (\pvar{gender\_flexible\_reason})\\
- Presenting concern: \pvar{presenting}\\
- Core concern: \pvar{core}\\
- Possible events between sessions (screening results): \pvar{developments}

\smallskip
\textbf{\#\# Original dialogue}\\
\pvar{dialogue}

\smallskip
\textbf{\#\# Fields of the scenario sheet}\\
\textbf{1. age}: age range (e.g., 40s, late 20s), without parentheses. If the original dialogue gives an age, use a close age range; otherwise, a natural age range for the age group.\\
\textbf{2. gender\_note}: In the original dialogue, this person is portrayed as ``\pvar{orig\_gender}.'' Write the text with natural expressions for this gender (e.g., husband or wife, father or mother). Then write in one sentence the parts that must be changed if a participant of another gender plays the role (e.g., if a man plays the role, change ``husband'' to ``wife'' and ``mother'' to ``father''). Replace only the words referring to the person, so that who is whose family does not change (e.g., the person's mother-in-law becomes their own mother if the person becomes a man). Leave it blank if nothing needs to be changed.\\
\textbf{3. occupation}: occupation or position (short).\\
\textbf{4. profile}: basic profile (two to three sentences, about 100 characters), such as work, living situation, and family.\\
\textbf{5. reason}: reason for seeking counseling (one to two sentences, about 80 characters).\\
\textbf{6. history}: history so far (four to five facts that must not be changed, about 250 characters in total): since when and what happened.\\
\textbf{7. feelings}: current feelings (three to four items, about 150 characters in total), such as worries, wishes, and conflicts.\\
\textbf{8. session2}: about session 2, about one week later. \textit{event}: one event that happened during the week (concrete). \textit{feeling\_options}: two directions of feeling after the previous session (the participant chooses the closer one; one positive and one negative). \textit{disclose}: things the person may talk about if they feel ready (facts or feelings the person is already aware of but has not yet talked about).\\
\textbf{9. session3}: about session 3, another week later. \textit{event}: one event that happened during the week. \textit{dilemma}: what the person is unsure about doing next (two to three options). \textit{disclose}: things the person may talk about if they feel ready (different from session 2).\\
\textbf{10. prep}: preparation. Three to four questions specific to this person that may be asked in the counseling. Write only the questions, not the answers (e.g., ``What exactly does your boss say to you?''). General questions, such as since when, sleep, and family structure, are covered in the common material, so do not include them here.

\smallskip
\textbf{\#\# Output format (JSON)}
\begin{verbatim}
{"age": "", "gender_note": "", "occupation": "", "profile": "", "reason": "",
 "history": ["", "", "", ""], "feelings": ["", "", ""],
 "session2": {"event": "", "feeling_options": ["", ""], "disclose": ""},
 "session3": {"event": "", "dilemma": ["", ""], "disclose": ""},
 "prep": ["", "", ""]}
\end{verbatim}
\end{promptbox}
\caption{Prompt for generating scenario sheets (Section~\ref{sec:scenarios}). Variables in braces are filled with the original dialogue and its screening results.}
\label{fig:prompt-sheet}
\end{figure*}

\begin{figure*}[tp]
\begin{minipage}[t]{0.495\textwidth}
\begin{examplebox}{Summary for the client}
\textbf{What you talked about last time (situation and events)}\par
\textbullet~You are [name], 38 years old, living alone and working several part-time jobs. You said you have no particularly close friends at work.\par
\textbullet~Since one of your high-school classmates got married last year, the same three of you have been having dinner about once a month. You find it hard to turn down their invitations, which sometimes leaves no room in your schedule.\par
\textbullet~A says whatever comes to mind and sometimes comments on your figure, saying ``you're the athletic type, after all.'' You let it pass with ``you think so?'' B is a gentle person who brings you into the conversation; you said you sometimes want to talk with B alone but find it hard to ask.\par
\textbullet~You said that you find it easy to talk one-on-one, but in a group of three or more, with friends or anyone else, you only react and swallow what you want to say.\par
\smallskip
\textbf{Feelings you talked about last time}\par
\textbullet~You said the dinners are fun, your friends are important to you, and you would hate to stop seeing them. When your schedule is packed, you get tired, and when they mention your thick legs, which you have long been self-conscious about, you later feel hurt. You said you also wonder whether you are too sensitive, and that you are afraid they will look displeased if you tell them.\par
\smallskip
\textbf{What you discussed or decided with the counselor}\par
\textbullet~You said that thinking of it as ``choosing not to say it myself'' so as not to disturb the group makes you feel a little better. You also talked about taking the remarks as praise rather than criticism and about seeing them as A's issue, and said you want to remember these new ways of thinking.\par
\smallskip
\textbf{Topics carried over to the next session}\par
\textbullet~It came up that you will keep thinking together about broadening how you see events and about how to convey what you want to say.
\end{examplebox}
\end{minipage}\hfill
\begin{minipage}[t]{0.495\textwidth}
\begin{examplebox}{Notes by the counselor}
\textbf{Important things newly learned this time}\par
\textbullet~She is bothered that she cannot express her opinions because she does not want to get hurt.\par
\textbullet~Her sense of self-denial, e.g., about her complexes, is rather strong.\par
\textbullet~She realized that she is choosing the situation she is in.\par
\textbullet~She took up the perspective of how she interprets things.\par
\textbullet~She may have become more concerned that she worries too much.\par
\smallskip
\textbf{Current understanding of the client's chief complaint and goals}\par
\textbullet~She wants to become able to express her opinions.\par
\textbullet~Since she partly worries too much, she wants to broaden how she sees things and think more easily.\par
\textbullet~Ways to adjust her schedule, given her tendency to overpack it because she cannot say no, and ways to deal with fatigue.\par
\smallskip
\textbf{Unresolved issues}\par
\textbullet~Because she cannot express her opinions, she cannot say no, overpacks her schedule, and gets tired.\par
\textbullet~Whether she wants to become able to express her opinions.\par
\smallskip
\textbf{What to check or address next time}\par
\textbullet~Her reflections on the insights from the last session.\par
\textbullet~Anything she has tried in terms of broadening how she sees things.\par
\textbullet~What concerns her now.\par
\textbullet~How she now thinks about her question of whether she worries too much.\par
\textbullet~Re-clarify and confirm her chief complaint and goal: whether she wants to become able to express her opinions while broadening and deepening how she sees things, or to broaden how she sees things so that she does not dwell on them whether or not she expresses her opinions.\par
\textbullet~Since a hypothesis of self-denial can be formed, suggest exercises to raise her self-esteem.
\end{examplebox}
\end{minipage}
\caption{Examples of the between-session materials from the same client--counselor pair and the same (first) session, translated from Japanese. Left: the summary that the client read before the second session; the persona's name, chosen by the client, is masked. Right: the notes that the counselor wrote after the session.}
\label{fig:between}
\end{figure*}

\section{Participant Details}
\label{app:participants}

Table~\ref{tab:client-demo} shows the gender and age distribution of the 45 client-role players, based on the participant questionnaire in the collection system.

\begin{table}[!htb]
  \centering
  \small
  \setlength{\tabcolsep}{10pt}
  \begin{tabular}{@{}lrrr@{}}
    \toprule
    \textbf{Age} & \textbf{Male} & \textbf{Female} & \textbf{Total} \\
    \midrule
    20s & 7 & 5 & 12 \\
    30s & 2 & 5 & 7 \\
    40s & 6 & 8 & 14 \\
    50s & 2 & 8 & 10 \\
    60s or older & 1 & 1 & 2 \\
    \midrule
    Total & 18 & 27 & 45 \\
    \bottomrule
  \end{tabular}
  \caption{Gender and age distribution of the client-role players. Ages are the participants' own, not those of the personas they played.}
  \label{tab:client-demo}
\end{table}

\section{Examples of Between-Session Materials}
\label{app:examples}

Figure~\ref{fig:between} shows, for one client--counselor pair, the summary of the first session that the client read before the second session and the notes that the counselor wrote after the first session (\S\ref{sec:recording}), translated from Japanese.

\section{Post-Session Questionnaires}
\label{app:questionnaire}

Table~\ref{tab:questionnaire} lists all items of the post-session questionnaires for clients and counselors (\S\ref{sec:questionnaire}), translated from Japanese.
Rating items use a 6-point scale: 0 (not at all), 1 (hardly), 2 (a little), 3 (somewhat), 4 (fairly), and 5 (very much).

{Each group of items serves a purpose:
\begin{itemize}[leftmargin=*, topsep=2pt, itemsep=2pt, parsep=0pt]
  \item \textbf{KokoroChat items (q1--q10).} They keep the session-level evaluation comparable with the text-based KokoroChat, so that the two datasets can be studied together.
  \item \textbf{Continuity (q12).} It checks whether the multi-session setting works as intended, that is, whether the client felt that the counselor built on the previous session.
  \item \textbf{Nonverbal behavior (q14--q17).} Because \ours{} records video and audio, these items ask how the client perceived the counselor's facial expressions, tone of voice, nods and backchannels, and pauses, which can be related to the recordings.
  \item \textbf{Wish to consult again (q11).} It reflects whether the client would continue counseling.
  \item \textbf{Role-play quality (q13, d1--d3).} The client's rating of staying in character and the counselor's ratings of the role-play check its quality from both sides.
  \item \textbf{Counselor's predictions (a1--a5).} They use the same wording as the paired client items, so that the counselor's understanding of the client can be measured directly against the client's own answers.
  \item \textbf{Session notes (c1--c5).} They record the counselor's understanding of the case between sessions, as in real practice; counselors review them before the next session (\S\ref{sec:recording}).
\end{itemize}}

{\paragraph{Analysis.}
Table~\ref{tab:questionnaire} also gives the mean of each rating item.
Clients rated the sessions highly: the ten KokoroChat items average 4.04 (Cronbach's $\alpha=.95$), ranging from 3.77 for working on what they wanted (q5) to 4.34 for feeling respected (q2), and 12 sessions received 5 on all ten.
The continuity item averages 4.30, indicating that clients felt the counselor built on the previous session.
The nonverbal items average 4.21 and correlate with the ten KokoroChat items (Spearman $\rho=.71$ over sessions), as does the wish to consult the counselor again (4.10; $\rho=.79$).
Ratings changed little across sessions: the largest changes were a rise in hope (q4: 3.76, 3.84, and 4.13 in the first to third sessions) and a drop in the rhythm of the exchange (q7: 4.02, 3.69, and 3.67), neither significant after correcting for the 17 items (Friedman tests).
Both sides rated the role-play as natural (q13: 4.04; d1: 3.99; d2: 4.14), although the client's and the counselor's ratings of the same session were unrelated ($\rho=.09$).
The counselors' predictions (a1--a5: 3.41--3.53) were lower than the clients' own answers to the paired items (4.01--4.18): in the first session, by 0.62 points on average, with predictions lower than the client's answer in 56\% of the cases and higher in only 11\% ($p<.001$, Wilcoxon signed-rank test on session means).
This gap does not shrink in later sessions (0.64 in the second and 0.63 in the third; $p=.91$ between the first and second sessions of the same clients).}

\begin{table*}[p]
  \centering
  \scriptsize
  \renewcommand{\arraystretch}{1.08}
  \begin{tabularx}{\textwidth}{@{}>{\raggedright\bfseries\arraybackslash}p{2.3cm}X@{}}
    \toprule
    \multicolumn{2}{@{}l}{\small\textbf{Common rules and preparation} (shared by all scenarios)} \\
    \midrule
    Common rules & \textbullet~The scenario is not a script but material for understanding the person you play. Read it carefully before the session, and do not look at the sheet while talking during the session. If you cannot remember a detail, you may decide it on the spot so that it fits the person.\newline
      \textbullet~You may speak and express your feelings in your own natural way. However, do not talk about your own real experiences or medical history, or real names of people, companies, etc.\newline
      \textbullet~Decide the person's name freely yourself (avoid the names of real people).\newline
      \textbullet~Before the session, decide the person's specific age according to the age range on the scenario (e.g., 28 for ``late 20s''). The counselor may ask you.\newline
      \textbullet~If the gender field says ``(male OK)'' or similar, you may play the role in your own gender. In that case, change the parts marked with an asterisk accordingly.\newline
      \textbullet~Talk based on the ``history so far.'' You may freely decide details (e.g., what your workplace is like or the names of family members). Do not use real names of people or companies, or your own personal information.\newline
      \textbullet~There is no need to exaggerate. Do not try to put on facial expressions or a manner of speaking; imagine the person's feelings and talk.\newline
      \textbullet~Talk about the ``events'' for sessions 2 and 3 as things that happened in the week before that session. Do not mention them in an earlier session.\newline
      \textbullet~Talk about the ``things you may talk about if you feel ready'' when you feel it is all right to do so during the counseling. It is fine if the session ends without your talking about them.\newline
      \textbullet~For the ``feelings'' in sessions 2 and 3, choose the one closer to how you felt after the previous session.\newline
      \textbullet~After each session, note down any details you decided on the spot, and keep them the same in the next session.\newline
      \textbullet~If it becomes hard for you, you can stop at any time. \\
    Preparation (questions asked in many sessions) & The following questions are often asked in any counseling session. It may help to think in advance about how the person would answer.\newline
      \textbullet~Since when the concern has continued\newline
      \textbullet~How sleep, eating, and physical condition are\newline
      \textbullet~Family structure and who lives with the person\newline
      \textbullet~Whether there is someone the person usually talks to\newline
      \textbullet~How the person has coped so far\newline
      \textbullet~What the person hopes to achieve through counseling\newline
      At the end of each sheet, there are also questions specific to the person that may be asked. \\
    \midrule[\heavyrulewidth]
    \multicolumn{2}{@{}l}{\small\textbf{Example scenario}\quad 30s \;|\; Family (marital) \;|\; Female (male OK) \;|\; Office worker in a dual-income couple} \\
    \midrule
    Topic & Family (marital): husband rarely helps with housework \\
    Gender note & * If a man plays the role, replace ``husband'' with ``wife.'' \\
    Profile & Married about three months ago, and has lived with her husband for about two years including the time before marriage. Both work, and both have been busy with work lately. They have no children. \\
    Reason for seeking counseling & Tired of doing most of the housework even though both work, and of asking her husband again and again without lasting change. On days she comes home late from work, she wants her husband to prepare a simple meal. \\
    History so far & \textbullet~Since they started living together, she has mainly done the housework. At first, this was not a major complaint.\newline
      \textbullet~Recently her work has become busier, and on some days she comes home later than her husband, but her share of the housework has hardly changed.\newline
      \textbullet~She has told her husband several times that she wants him to do housework. He sometimes washes the dishes right after, but it has not become a habit.\newline
      \textbullet~Her husband leaves for work early and takes out the garbage. He has hardly ever cooked, but he can handle frozen and instant food.\newline
      \textbullet~In her husband's family, his mother was a full-time homemaker and his father worked. In her own family, both parents worked and could do housework, though her mother did most of it. \\
    Current feelings & \textbullet~It is especially hard when she comes home tired and her husband asks for a meal while playing video games.\newline
      \textbullet~She feels that her husband sees housework as women's work, and feels a sense of unfairness and irritation.\newline
      \textbullet~She thinks that because she took on the housework first, he may have come to take it for granted.\newline
      \textbullet~She worries that if they have a child in the future, her burden will grow even larger. \\
    Session 2 (about one week later) & \textit{Event this week:} One day this week when she came home late from work, her husband asked her about dinner. He had not prepared anything, and she ended up having to think about the meal after getting home.\newline
      \textit{Feelings (choose the closer one after the previous session):}\newline
      $\Box$ The counseling helped her sort out what she wants, and she would like to think about concrete ways to ask, such as for a simple meal.\newline
      $\Box$ She feels that nothing will change no matter how many times she asks, and that she will end up arranging everything again.\newline
      \textit{May talk about if ready:} She feels that by finishing the housework ahead of him, she may have reduced his chances to act on his own. Thinking this way, she also blames herself. \\
    Session 3 (another week later) & \textit{Event this week:} On the weekend, they used frozen food for dinner, and the couple heated it up and made a simple side dish together.\newline
      \textit{Unsure about:}\newline
      \textbullet~Discussing the division of housework again in concrete terms.\newline
      \textbullet~First, making more opportunities to prepare simple meals together.\newline
      \textbullet~Since she is tired of asking, doing it herself for a while to see how things go.\newline
      \textit{May talk about if ready:} When she asks her husband, she has to explain what to do and how, so she feels her burden does not decrease even when she asks. \\
    Preparation (questions you may be asked) & \textbullet~Which housework tasks she usually does, and how often.\newline
      \textbullet~Which tasks she asks her husband to do, and how she asks.\newline
      \textbullet~What kind of meal would help on days she comes home late.\newline
      \textbullet~How she feels when her husband does housework. \\
    \bottomrule
  \end{tabularx}
  \caption{English translation of an example scenario sheet, together with the common rules shown to all clients.}
  \label{tab:scenario-example}
\end{table*}

\begin{table*}[tp]
  \centering
  \small
  \renewcommand{\arraystretch}{1.12}
  \newcommand{\qbar}[2]{\multicolumn{4}{@{}>{\columncolor{gray!12}[0pt][0pt]}p{\dimexpr\linewidth\relax}@{}}{\hspace{3pt}\textbf{#1}\hfill{\footnotesize\color{black!55}#2}\hspace{3pt}}}
  \newcommand{\qid}[1]{{\footnotesize\ttfamily\color{black!55}#1}}
  \newcommand{\qnote}[1]{{\footnotesize\color{black!55}#1}}
  \begin{minipage}[t]{0.485\textwidth}
  \begin{tabularx}{\linewidth}[t]{@{}l>{\raggedright\arraybackslash}Xrr@{}}
    \toprule
    \multicolumn{3}{@{}l@{}}{\textbf{Client questionnaire}\quad\qnote{17 items (16 in S1)}} & \qnote{Mean} \\
    \midrule
    \qbar{Shared with KokoroChat}{0--5} \\
    \qid{q1} & I felt listened to and understood. & & 4.18 \\
    \qid{q2} & I felt respected. & & 4.34 \\
    \qid{q3} & I had new insights or experiences. & & 4.05 \\
    \qid{q4} & I felt hope or expectation. & & 3.91 \\
    \qid{q5} & I was able to work on what I wanted to. & & 3.77 \\
    \qid{q6} & I was able to work on things while thinking together with the counselor. & & 4.01 \\
    \qid{q7} & The rhythm of the exchange suited me. & & 3.79 \\
    \qid{q8} & The exchange was comfortable. & & 4.03 \\
    \qid{q9} & Overall, the session was appropriate and good. & & 4.21 \\
    \qid{q10} & This session was worthwhile. & & 4.08 \\
    \qbar{Continuity}{0--5} \\
    \qid{q12} & I felt that the counselor built on what I had said in the previous session. & \qnote{S2--3} & 4.30 \\
    \qbar{Nonverbal behavior}{0--5} \\
    \qid{q14} & The counselor's facial expressions made it easier to talk. & & 4.17 \\
    \qid{q15} & The counselor's tone of voice was pleasant. & & 4.24 \\
    \qid{q16} & From the counselor's nods and backchannels, I felt that they were following me. & & 4.27 \\
    \qid{q17} & Even with silences or pauses, I could talk without feeling rushed. & & 4.17 \\
    \qbar{Other}{0--5 / free text} \\
    \qid{q11} & I would like to consult this counselor again. & & 4.10 \\
    \qid{q13} & I was able to stay in character while talking. & & 4.04 \\
    \qid{--} & What left an impression (free text, optional). & & \\
    \bottomrule
  \end{tabularx}
  \end{minipage}\hfill
  \begin{minipage}[t]{0.485\textwidth}
  \begin{tabularx}{\linewidth}[t]{@{}l>{\raggedright\arraybackslash}Xrr@{}}
    \toprule
    \multicolumn{3}{@{}l@{}}{\textbf{Counselor questionnaire}\quad\qnote{7 items + session notes}} & \qnote{Mean} \\
    \midrule
    \qbar{A\enspace Prediction of the client's evaluation}{0--5\enspace$\rightarrow$ client item} \\
    \qid{a1} & The client felt listened to and understood. & \qid{q1} & 3.53 \\
    \qid{a2} & The client had new insights or experiences. & \qid{q3} & 3.46 \\
    \qid{a3} & The client felt that we worked on things while thinking together. & \qid{q6} & 3.41 \\
    \qid{a4} & This session was worthwhile for the client. & \qid{q10} & 3.45 \\
    \qid{a5} & The client would like to consult me again. & \qid{q11} & 3.42 \\
    \qbar{C\enspace Session notes}{free text, 1--3 points each} \\
    \qid{c1} & Important things newly learned in this session. & & \\
    \qid{c2} & Current understanding of the client's chief complaint and goals. & & \\
    \qid{c3} & Issues left from the previous session that were addressed or resolved. & \qnote{S2--3} & \\
    \qid{c4} & Unresolved issues. & & \\
    \qid{c5} & What to check or address in the next session. & \qnote{S1--2} & \\
    \qbar{D\enspace Quality of the role-play}{0--5 / free text} \\
    \qid{d1} & The client spoke naturally, close to real counseling. & & 3.99 \\
    \qid{d2} & The client's setting and state were consistent with the previous session. & \qnote{S2--3} & 4.14 \\
    \qid{d3} & Anything unnatural (free text, optional). & & \\
    \bottomrule
  \end{tabularx}
  \end{minipage}
  \caption{Items of the post-session questionnaires (translated from Japanese), in the order shown to participants. IDs follow the data files. Gray bars give the item groups and their answer format; S1--S3 mark items asked only in some sessions, and the client item that each of a1--a5 predicts is given in the third column. Mean: average rating over all 135 sessions (90 second and third sessions for S2--3 items).}
  \label{tab:questionnaire}
\end{table*}

\section{Experimental Details}
\label{app:exp}
\begingroup

The experiments are implemented in Python 3.11 with PyTorch 2.6.0, Transformers 5.13.0 (4.51.0 for MiniCPM-o and 5.27.1 for Qwen4 and LFM3-Omni), PEFT 0.19.1, scikit-learn 1.9.1, SciPy 1.17.1, the openSMILE Python package 2.6.0, and MediaPipe 1.2.3.

\paragraph{Windows.}
For each time point $t$, the utterance window is $[\max(s, t-15), t]$, where $s$ is the start of the target utterance, and the reaction window is $[t, t+15]$ in seconds.
Audio is taken from the mixed track of the side-by-side recording, resampled to 16\,kHz mono.

\paragraph{Text features.}
We use multilingual-E5-large\footnote{\url{https://huggingface.co/intfloat/multilingual-e5-large}} with the prefix ``query:'' and mean pooling.
The context input consists of the last six utterances excluding backchannels (each truncated to its last 200 characters) followed by the target utterance (its last 300 characters), and the reaction input is the first 300 characters of the client's next utterance, giving $2\times1024$ dimensions.

\paragraph{Audio features.}
We extract the 88 eGeMAPSv02 functionals with openSMILE~\citep{eyben2010opensmile} from each window and add six timing features: the response latency (clipped to $[-5, 10]$ seconds), the log durations of the target utterance and of the client's next utterance, the number of the client's backchannels during the target utterance, and the speech rates (characters per second) of both.

\paragraph{Video features.}
We sample frames at 2\,fps in $[t-15, t+15]$; the left and right halves of the side-by-side recording show the counselor and the client ($640\times360$ each).
Faces are detected with the MediaPipe BlazeFace short-range detector,\footnote{\url{https://ai.google.dev/edge/mediapipe/solutions/vision/face_detector}} which finds the client's face in 99\% of the frames, cropped with a 15\% margin, and classified into seven expressions by a ViT model~\citep{dosovitskiy2021vit} fine-tuned on FER2013~\citep{goodfellow2013challenges}.\footnote{\url{https://huggingface.co/trpakov/vit-face-expression}}
For the client before and after $t$ and for the counselor before $t$, we compute the mean and standard deviation of the expression probabilities, the detection rate, the standard deviation of the face position, and the mean face size (18 dimensions each).
We add the mean absolute frame difference of the client's side before and after $t$ as motion energy, giving 56 dimensions.

\paragraph{Ridge regression.}
Missing values are imputed with the training mean, and each standardized feature block is scaled by $1/\sqrt{d}$, where $d$ is its dimension, so that all blocks have equal weight.
For each item, the regularization strength is chosen from 25 values between $10^{-2}$ and $10^{4}$ by efficient leave-one-out cross-validation.
The targets are the ratings centered within each training session, and the training mean is added back to the predictions.

\paragraph{Multimodal LLMs.}
All models receive the same Japanese prompt (Figure~\ref{fig:prompt-pred} shows an English translation) and the same media: the side-by-side video sampled at 2\,fps and resized to $896\times256$, and the mixed audio at 16\,kHz.
The output is parsed as JSON and clipped to $[-3, +3]$, accepting a leading plus sign (e.g., \texttt{+1}), which JSON does not allow and which Qwen4 writes in about 11\% of its text-only outputs; invalid outputs (1.1\% for Gemma 4 with T+V, 1.9\% and 0.7\% for Qwen4 with T and T+V, and none otherwise) are counted as 0.
The settings of each model are as follows:
\begin{itemize}[leftmargin=*, topsep=2pt, itemsep=2pt, parsep=0pt]
  \item \textbf{Qwen3-Omni.}\footnote{\url{https://huggingface.co/Qwen/Qwen3-Omni-30B-A3B-Instruct}} It runs in bfloat16 with speech output disabled and greedy decoding with at most 60 new tokens.
  \item \textbf{MiniCPM-o 4.5.}\footnote{\url{https://huggingface.co/openbmb/MiniCPM-o-4_5}} It runs in bfloat16 with greedy decoding; following its model card, the text precedes the audio for T+A, the frames precede the text for T+V, and for T+A+V we use its omni mode, interleaving two frames and one second of audio for each second, followed by the text.
  \item \textbf{Gemma 4 12B} (instruction-tuned). It runs in bfloat16 with thinking disabled and greedy decoding; following its model card, the video precedes and the audio follows the text, and the frames are given timestamps at 2\,fps.
  \item \textbf{Qwen4-35B-A3B.} It runs in bfloat16 with reasoning disabled and greedy decoding with at most 80 new tokens; the video precedes the text, and the frames are given timestamps.
  \item \textbf{Gemini.} The two models, \texttt{gemini-4-hydrogen} and \texttt{gemini-4-neon} (accessed in December 2026), are called through the Batch API of the paid tier, with the thinking level set to low, JSON output enforced by a response schema, and default sampling settings; the uploaded media were deleted after the runs.
\end{itemize}

\paragraph{A smaller omni model.}
\begingroup
We also tested LFM3-Omni-2B\footnote{\url{https://huggingface.co/LiquidAI/LFM3-Omni-2B}}, a 2B model that accepts text, audio, and video, with the same prompt and inputs (bfloat16, greedy decoding, text output; the audio is given as a separate clip after the video and before the text).
It barely predicts the ratings: $\rho_w$ is .018 with T, .073 with +A, .037 with +V, and .070 with +AV, the detrended $\rho_w$ is at most .049, and the MAE is 1.58--1.90.
Half of its text-only outputs rate all six items $+3$, and 4.1\% of its T+A+V outputs are invalid, repeating the descriptions of the scale.
Audio improves it over text alone ($p<.001$), but it stays close to chance, so we do not list it in Table~\ref{tab:results}.
\endgroup

\paragraph{Fine-tuning.}
We fine-tune Gemma 4 12B with LoRA (rank 16, $\alpha=32$, dropout 0.05) on the query, key, value, output, and MLP projections of the language model (0.55\% of the parameters), using AdamW with a learning rate of $10^{-4}$, 20 warm-up steps, and linear decay, gradient accumulation over eight examples, and gradient checkpointing, for two epochs.
Computing the logits only for the answer tokens keeps the peak memory at 27--32\,GB, so one NVIDIA A100 (80\,GB) or RTX A6000 (48\,GB) suffices.
In each fold, the training data are the other two folds except one held-out counselor (9 sessions, 180 points), on whose sessions we choose the epoch by $\rho_w$ (the first or the second, depending on the fold and input), leaving 1,620 training points. With text and audio, the first epoch was chosen in two of the three folds, although the two epochs differed by only .003 and .030 in $\rho_w$ on the held-out counselor.
Training and inference take about 2.5 hours per fold with text and 10 hours with text, audio, and video on an A100.
Invalid greedy outputs (none with text and 0.4\% with text and video) are counted as 0.
For the expected-value read-out, we take the probabilities of the sign and digit tokens of each rating, given the greedy output as the prefix.
In a preliminary run with fewer data (880 training points), we also tried predicting the ratings with a classification or regression head on the hidden state of the last prompt token, which performed much worse ($\rho_w=.038$ and .090 with text).

\paragraph{Multi-session context.}
For the previous ratings, we list the 20 points of each previous session with their time, the last 120 characters of the counselor's utterance, and the six ratings; for the previous dialogue history, we give the full transcripts of the previous sessions without backchannels.
The context is inserted before the recent utterances in the prompt, which then has up to about 32,000 tokens.
We ran Gemma 4 in half precision (fp16) on two NVIDIA TITAN RTX GPUs; on the points we checked, its outputs were identical to those in bfloat16.

\paragraph{Per-item results.}
Table~\ref{tab:per-item} gives $\rho_w$ for each item.

\begin{table}[!htb] %
  \centering
  \small
  \setlength{\tabcolsep}{3.6pt}
  \begin{tabular}{@{}lrrrrrr@{}}
    \toprule
    \textbf{Model} & \multicolumn{1}{c}{\textbf{a1}} & \multicolumn{1}{c}{\textbf{a2}} & \multicolumn{1}{c}{\textbf{a3}} & \multicolumn{1}{c}{\textbf{b1}} & \multicolumn{1}{c}{\textbf{b2}} & \multicolumn{1}{c@{}}{\textbf{b3}} \\
    \midrule
    Position & .29 & .30 & .18 & .15 & .20 & .11 \\
    \midrule
    \multicolumn{7}{@{}l}{\textit{Ridge regression on features}} \\
    T & .29 & .25 & .15 & .18 & .25 & .16 \\
    A & .20 & .18 & .08 & .20 & .22 & .16 \\
    V & .12 & .12 & .02 & .09 & .13 & .06 \\
    T+A+V & .31 & .26 & .12 & .24 & .28 & .20 \\
    \midrule
    \multicolumn{7}{@{}l}{\textit{Zero-shot multimodal LLMs (T, then T+A+V)}} \\
    Qwen3-Omni & .05 & .06 & .06 & .19 & .19 & .09 \\
    \quad +A+V & .29 & .25 & .18 & .17 & .28 & .12 \\
    MiniCPM-o 4.5 & .17 & .23 & .15 & .19 & .24 & .15 \\
    \quad +A+V & .20 & .21 & .18 & .16 & .25 & .17 \\
    Gemma 4 12B & .25 & .25 & .12 & .19 & .27 & .07 \\
    \quad +A+V & .31 & .26 & .16 & .18 & .28 & .12 \\
    Qwen4-35B-A3B & .27 & .24 & .05 & .23 & .29 & .14 \\
    \quad +V & .31 & .24 & .06 & .24 & .33 & .16 \\
    Gemini Hydrogen & .30 & .29 & .14 & .26 & .36 & .18 \\
    \quad +A+V & .29 & .28 & .15 & .29 & .36 & .21 \\
    Gemini Neon & .35 & .35 & .18 & .29 & .39 & .20 \\
    \quad +A+V & .33 & .31 & .18 & .32 & .39 & .24 \\
    \midrule
    \multicolumn{7}{@{}l}{\textit{Fine-tuned Gemma 4 12B, exp.\ value}} \\
    T & .33 & .27 & .18 & .26 & .32 & .19 \\
    T+A+V & .35 & .27 & .19 & .27 & .34 & .19 \\
    \bottomrule
  \end{tabular}
  \caption{Within-session Spearman correlation $\rho_w$ for each item (a1: emotional state; a2: tension; a3: willingness to talk; b1: fit to feelings; b2: emotional impact; b3: ease of responding), on all 135 sessions.}
  \label{tab:per-item}
\end{table}

\begin{figure*}[t]
\begin{promptbox}{Prompt for Moment-Level Feedback Prediction (English Translation)}
\phead{System}
You are an expert in analyzing records of psychological counseling.

\smallskip
\phead{User}
\pvar{video} \pvar{audio}\\
The following is a scene from an online counseling session between a counselor and a client (the client is playing a role based on a given setting).
For the counselor's utterance about \pvar{minutes} minutes into the session (the target utterance), the client rated the following six items on a 7-point scale from $-3$ to $+3$ (0 is neutral) while rewatching the recording after the session.
\pvar{The attached audio / video (left: counselor, right: client) covers the interval from the end of the target utterance to about 15 seconds after it.}\\
Estimate the client's ratings.

\smallskip
A. When the client finished hearing the counselor's words (the target utterance), before starting to speak, what state was the client (in the role) in?\\
a1 Emotional state: $-3$ distressed, suffering \textasciitilde{} $+3$ at ease, calm\\
a2 Tension: $-3$ tense, guarded \textasciitilde{} $+3$ relaxed\\
a3 Willingness to talk: $-3$ hesitant to talk \textasciitilde{} $+3$ want to say more\\
B. How did the client (in the role) feel about the target utterance?\\
b1 Fit to feelings: $-3$ off the mark \textasciitilde{} $+3$ matched my feelings\\
b2 Emotional impact: $-3$ felt heavier \textasciitilde{} $+3$ felt lighter\\
b3 Ease of responding: $-3$ hard to respond \textasciitilde{} $+3$ easy to respond

\smallskip
\textbf{[Conversation so far (most recent)]}\\
\pvar{last ten utterances, e.g., ``Counselor: \ldots'' / ``Client: \ldots''}

\smallskip
\textbf{[Target utterance]}\\
Counselor: \pvar{target utterance}

\smallskip
\textbf{[Client's next utterance]}\\
Client: \pvar{client's next utterance}

\smallskip
Answer only in JSON of the following form: \{"a1": integer, "a2": integer, "a3": integer, "b1": integer, "b2": integer, "b3": integer\}
\end{promptbox}
\caption{Prompt for moment-level feedback prediction, used for all LLMs (\S\ref{sec:setup}). Variables in braces are filled for each time point; the media and the sentence about them are included only in the A and V conditions.}
\label{fig:prompt-pred}
\end{figure*}

\endgroup

\section{Additional Statistics of the Moment-Level Feedback}
\label{app:stats}
\begingroup %

\paragraph{Self-selected points.}
Clients chose their points throughout the session (50\% in the first half), and the ratings at these points are more extreme than at the fixed points, with larger standard deviations for all six items.
Of the self-selected points, 19\%, found in 78 of the 135 sessions, were chosen for a negative reason such as feeling misunderstood or awkward.
Their B ratings average $-0.66$, compared with $+2.03$ for points chosen for positive reasons, showing that the ratings agree with the reasons.

\paragraph{A and B items.}
The two groups are related but distinct: after removing each session's mean, the correlation between the means of the A and B items is $r=0.64$.

\paragraph{Relation to the post-session ratings.}
In contrast to the moment-level ratings, the post-session ratings are close to the ceiling: the ten KokoroChat items average 4.04 on the 0--5 scale, and in eight sessions the client gave 5 to every item.
Averaged over a session, both the A and B ratings correlate with the mean of these ten items ($\rho=0.56$ and 0.67, $p<.001$), so \textbf{the post-session ratings reflect the overall level of a session but not the moments at which the client felt worse}.

\paragraph{Items and reasons.}
Table~\ref{tab:item-stats} gives descriptive statistics for each item and the correlations between items.
At the self-selected points, clients chose 1.47 reasons on average: felt understood (693), felt relieved (498), helpful or gave insight (418), hard to talk or awkward (153), felt misunderstood (75), felt hurt (61), and other (82); 34\% of the points have a comment.

\begin{table}[t]
  \centering
  \small
  \setlength{\tabcolsep}{3.4pt}
  \begin{tabular}{@{}lrrrrrr@{}}
    \toprule
    & \multicolumn{1}{c}{\textbf{a1}} & \multicolumn{1}{c}{\textbf{a2}} & \multicolumn{1}{c}{\textbf{a3}} & \multicolumn{1}{c}{\textbf{b1}} & \multicolumn{1}{c}{\textbf{b2}} & \multicolumn{1}{c@{}}{\textbf{b3}} \\
    \midrule
    Mean & 0.95 & 1.04 & 1.25 & 1.57 & 1.32 & 1.34 \\
    SD & 1.51 & 1.47 & 1.44 & 1.31 & 1.41 & 1.45 \\
    Negative (\%) & 21.9 & 20.7 & 15.7 & 9.1 & 13.2 & 15.1 \\
    Mean, fixed & 0.92 & 1.03 & 1.22 & 1.52 & 1.18 & 1.29 \\
    Mean, self-sel. & 0.97 & 1.06 & 1.29 & 1.62 & 1.45 & 1.39 \\
    SD, fixed & 1.46 & 1.43 & 1.40 & 1.23 & 1.34 & 1.40 \\
    SD, self-sel. & 1.55 & 1.51 & 1.48 & 1.39 & 1.48 & 1.50 \\
    ICC(1) & .46 & .40 & .44 & .42 & .35 & .41 \\
    \midrule
    a2 & .85 & & & & & \\
    a3 & .68 & .71 & & & & \\
    b1 & .52 & .54 & .64 & & & \\
    b2 & .62 & .64 & .66 & .74 & & \\
    b3 & .55 & .59 & .72 & .73 & .78 & \\
    \bottomrule
  \end{tabular}
  \caption{Descriptive statistics of the moment-level ratings (top) and Spearman correlations between the items over all time points (bottom).}
  \label{tab:item-stats}
\end{table}

\paragraph{Example.}
Figure~\ref{fig:example} shows six consecutive rated points of a second session (a job-hunting role play of about 50 minutes).
Each row shows the recording one second after the rated counselor utterance (mosaicked; counselor left, client right), the automatic transcript around the utterance (trimmed at ``\ldots'') with our English translation, and the client's ratings, with the reasons and comment given at self-selected points.
Over these twelve minutes, the client's state turns from negative to positive as the conversation moves from job hunting to the client's father and baseball.
At 14:17, the counselor's reflection of the client's own word (``pathetic'') was rated negatively on all six items, and at 18:21, the client felt distressed ($-3$) while finding the counselor's question fitting ($+2$).
Such reactions differ between the A and B items and are hard to tell from the transcript alone.

\begin{figure*}[p]
  \centering
  \includegraphics[width=\textwidth]{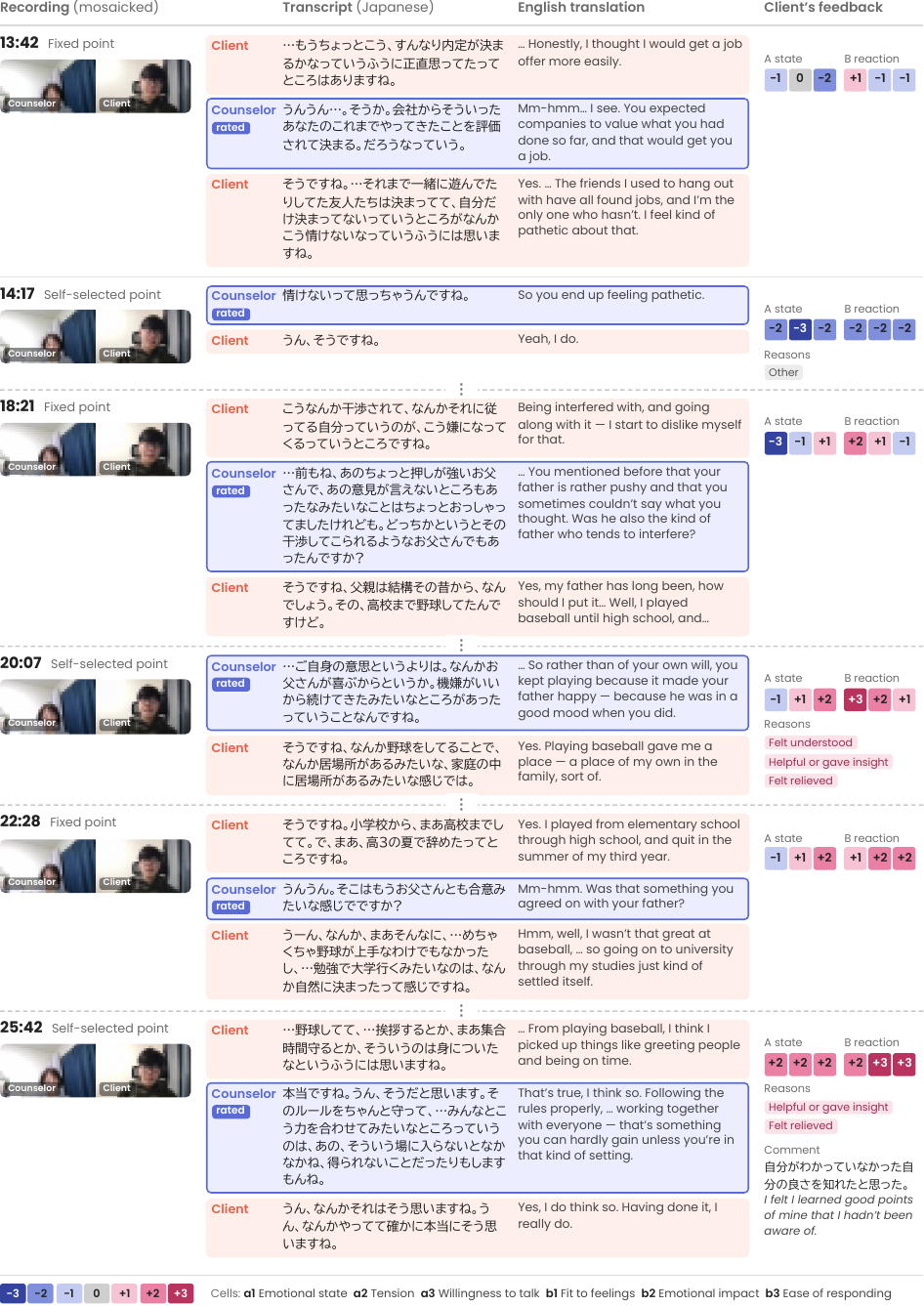}
  \caption{\textbf{An example of moment-level client feedback.}
    Six consecutive rated points (13:42--25:42) of a second session (job-hunting role play, about 50 minutes).
    The unrated dialogue between the points is omitted.
    The client's ratings of their state (A) and of their reaction to the utterance (B) ($-3$ to $+3$), with the reasons and comment given at self-selected points.}
  \label{fig:example}
\end{figure*}

\endgroup

\end{document}